%% file: aaai2027-template.tex
\documentclass[letterpaper]{article} 
\usepackage[preprint]{aaai2027}  
\usepackage[hyphens]{url}  
\usepackage{graphicx} 
\usepackage{natbib}  
\usepackage{caption} 
\usepackage{algorithm}
\usepackage{algpseudocode}
\usepackage{booktabs}
\usepackage{array}

\usepackage{mathtools}
\usepackage{amssymb}
\usepackage{subcaption}
\usepackage{tikz}
\usetikzlibrary{fit,positioning,shapes,arrows}
\usepackage{soul}
\usepackage{float}

\def\includetodo{0}  

\def\displaySuppMat{1}  

 \if \includetodo1
    \usepackage[textsize=footnotesize,color=orange!10]{todonotes}
\else
    \usepackage[disable,textsize=tiny]{todonotes}
\fi

\usepackage{enumitem}

\input{commands}

\title{Probabilistic Time-aligned Tensor Decomposition for Spike Count Data}

\author{
    Yididiya Y. Nadew\textsuperscript{\rm 1},
    Xuhui Fan\textsuperscript{\rm 2},
    Christopher John Quinn\textsuperscript{\rm 1}
}
\affiliations{
    \textsuperscript{\rm 1}Iowa State University\\
    \textsuperscript{\rm 2}Macquarie University
}

\begin{document}

\maketitle

\input{sections/abstract}

\input{sections/introduction}
\input{sections/related_works}

\input{sections/model}
\input{sections/inference}
\input{sections/experiments}

\section{Conclusion}

We proposed a novel probabilistic tensor decomposition model for neural spike count data that jointly infers factors along with trial-specific distortions to account for commonly seen trial-to-trial variability in neuroscience experiments.
Our proposed class of warping functions enables the flexibility of capturing trial-to-trial variability without being too flexible that leads to overfitting or prohibitive computational cost.
One future direction that could lead to further improvements is to account for (some) neuron-specific delay factors. \cite{williams2020combining}
propose each neuron-factor pair to have a delay parameter, which we believe may be overparameterized, at least for typical data set sizes.
Nonetheless, accounting for trial-to-trial variability differently for different cortical layers or different brain areas could lead to further improvements.
Finally, \tted\ could be extended to trials with variable lengths, which are common in behavioral experiments.

\bibliography{refs.current}

\if \displaySuppMat1

\cleardoublepage

\appendix
\onecolumn %
\setcounter{secnumdepth}{1} %
\input{sections/appendix}

\fi

\end{document}

%% file: commands.tex
\newcommand{\tted}{\texttt{TTeD}}
\newcommand{\bb}[1]{\mathbb{#1}}

\newcommand{\cali}[1]{\mathcal{#1}}
\newcommand{\bs}[1]{\boldsymbol{#1}}

\newcommand{\KL}[1]{\text{KL}[#1]}
\newcommand{\E}[2][]{\mathbb{E}_{#1}[#2]}

\newcommand{\X}[1]{\mathcal{X}_{#1}}
\newcommand{\Y}[1]{\mathcal{Y}_{#1}}
\newcommand{\W}[1]{\mathcal{W}_{#1}}
\newcommand{\cO}[1]{\mathcal{O}_{#1}}
\newcommand{\U}[1]{\mathcal{U}_{#1}}
\newcommand{\F}[1]{\mathcal{F}_{#1}}

\newcommand{\diag}{\text{diag}}

\newcommand{\tstd}{TimeShifted-TD}

%% file: sections/abstract.tex
\begin{abstract}

In neuroscience, experiments are often conducted in repeated trials under controlled conditions, yielding high-dimensional spike count data sets. A central challenge is to disentangle and interpret the multiple sources of variability across trials, time, and neurons. Tensor decomposition is a widely used framework for uncovering such variability via a low-dimensional representation. However, multi-trial neural data often exhibit temporal distortions, such as shifts, stretches, and compressions, that violate the assumptions of standard tensor models. Recent approaches incorporate parametric time-warping to align the trials into a common temporal profile. Yet these methods require the selection of warping functions and a complex fitting procedure, limiting their broader applicability. In this work, we present an efficient, probabilistic \underline{T}ime-aligned \underline{Te}nsor \underline{D}ecomposition (\tted) model based on smooth Gaussian processes and a rich class of warping functions. Our inference jointly learns latent factors and trial alignments in a principled manner. We present experiments on both synthetic and real-world data sets that show the effectiveness of our method.

\end{abstract}

%% file: sections/introduction.tex
\section{Introduction}

Advancements in recording techniques, such as high-density neural probes \citep{jun2017fully}, have made large-scale recordings of neural populations ubiquitous. Leveraging these techniques, researchers conduct large-scale experiments that record the activity of neural populations under varying experimental conditions across repeated trials, resulting in high-dimensional data sets.
A central aim in computational neuroscience is to disentangle and interpret the sources of variability present in large neural data sets. To this end, a range of unsupervised learning methods, commonly called latent variable models (LVMs)
\citep{yu2008gaussian, pandarinath2018inferring, williams2018unsupervised,  soulat2021probabilistic},
have been applied to extract interpretable latent factors that explain the variability in the recordings. A common assumption in these models is that the underlying neural activity varies within a low-dimensional subspace and that its variability can be decomposed along the trial, time, and neuron dimensions.
Among these sources of variability, trial-to-trial variability is a common phenomenon across neural data sets.
See Figure~\ref{fig:tted_schema}(A) for a visualization of recordings exhibiting trial-to-trial variability.

Even under tightly controlled conditions, neural responses exhibit trial-to-trial variability due to uncontrolled factors such as  %
fluctuations in subjects' attentiveness \citep{cohen2011attention}  %
and variability in reaction and movement onset latency in behavioral experiments \citep{pei2021neural, gilja2012high, dhawale2017automated}.
To address trial-to-trial variability, two main modeling approaches have been proposed.
The first approach analyzes ``single-trial'' dynamics independently for each repeated trial \citep{yu2008gaussian, kao2015single, keshtkaran2022large}.  The second directly accounts for the variability along trials, while also learning \textit{shared} dynamics across repeated trials.
The main advantage of the second approach is that it pools statistical power across trials to learn reliable latent factors that are robust to noise.
Notable examples of the second approach  apply tensor decomposition where the factors associated with trials, also known as \textit{trial factors}, capture the variability along the trial axis and scale the amplitude of each latent component on each trial \citep{onken2016using, williams2018unsupervised, soulat2021probabilistic}.

However, these methods implicitly assume that every trial follows the same time course: trial factors capture only variability in the \textit{amplitude} of each component. In practice, trials also differ in their \textit{timing}, with responses shifted, stretched, or compressed relative to one another (Figure~\ref{fig:tted_schema}A).
\citet{williams2020discovering}'s \textit{affinewarp}  aligns the spike observations directly to a shared template.
\citet{williams2020combining} extended \textit{affinewarp}'s shift-based warps to tensor decomposition (\tstd).
Both rely on non-differentiable warping objectives that require a \textit{random search} over warp parameters. The piecewise-linear warps of \textit{affinewarp} capture non-linear distortions, but selecting the number and location of knots is combinatorially hard and prone to overfitting. Combined with the number of components and smoothness penalties in \tstd, this hinders efficient model selection. In addition, \tstd\ learns the template dynamics via a square loss objective, a poor fit for discrete spike count data. Conversely, VBGCP \citep{soulat2021probabilistic} employs a discrete likelihood suited to the over-dispersed, non-negative nature of spike counts, but offers no mechanism to correct for temporal distortions across trials. %

In this work, we introduce a Bayesian \underline{T}ime-aligned \underline{Te}nsor \underline{D}ecomposition (\tted) model for spike count data sets that is robust to trial-to-trial timing noise. \tted\ first extends standard TD  by inducing smoothness on temporal factors across time via a smooth Gaussian process prior. \tted\ then accounts for trial-to-trial variability by modeling individual temporal factors per trial, while also encoding their similarities.
In addition,  through a rich family of non-linear warping functions and model selection priors, \tted\  learns a concise, time-aligned latent representation of spike count data sets.
Our key contributions are summarized as follows.
\begin{itemize}
    \item We propose a Bayesian tensor decomposition model with a \textit{novel factorization} that encodes variability in trial dynamics in spike count data sets.

    \item We propose a flexible class of non-linear warping functions to align time dynamics across trials. %
    \item We develop a fast variational algorithm that jointly optimizes the warping functions and the latent factors with respect to an approximate marginal log-likelihood, in contrast to the disjoint, non-differentiable random search used by prior alignment methods. We propose an efficient inference of temporal factors via state-space models.
    \item We present both synthetic and real-world experiments that show our method is robust to trial-to-trial timing noise and outperforms SOTA methods both quantitatively, with more accurate held-out reconstructions, and qualitatively, by revealing stronger shared patterns across trials once they are aligned.
\end{itemize}

%% file: sections/related_works.tex
\section{Related Work} \label{section:related_work}

We briefly highlight the closest related works.

Tensor decomposition (TD) is a class of unsupervised learning methods that disentangle latent factors contributing to variability within multi-dimensional data sets \citep{kolda2009tensor}. %
TD has been used in neuroscience to analyze spike count data. \citet{williams2018unsupervised} proposed Tensor Component Analysis (TCA), a non-probabilistic tensor decomposition method for neural spike data.
Subsequent works have extended TCA along different dimensions, the two closest of which to ours are \citet{williams2020combining} and \citet{soulat2021probabilistic}.

\citet{soulat2021probabilistic} proposed a fast Bayesian tensor decomposition with a likelihood suited to count data, but treats the temporal factors no differently than the trial or neuron factors: it neither imposes smoothness across time nor accounts for trial-to-trial timing variability.
\citet{williams2020combining} proposed \tstd, an extension of TCA that captures temporal distortions across trials by learning trial-specific time-warping functions and a shared template, directly extending \textit{affinewarp} \citep{williams2020discovering}.
Despite the breadth of the tensor decomposition literature, it remains, to our knowledge, the only work to incorporate time warping into a tensor decomposition model.
The warping method requires selecting a warping function class (shift, linear, or piecewise-linear) and a number of hyperparameters per trial, solved via random search, and fits the template using a square-loss objective that does not suit count-valued data.
However, due to the instability in the learning objective and random search procedure, \tstd\ was limited to only shift warping functions and evaluated only on synthetic data sets.
In addition, the warping approach follows ``output warping'' via an affine transformation of a shared template, whereas in \tted\ we instead warp the inputs. This distinction allows our model to not only capture the trial-to-trial variability, but also implicitly account for correlations across time.

Beyond tensor decomposition, \citet{duncker2018temporal} align trials in a factor analysis model with a two-layer Gaussian process, whose warps are not constrained to be monotonic and which requires a sparse inducing-point approximation. In contrast, the warping functions of \tted\ are monotonic by construction, and its temporal Gaussian process is exact.

In this work, we propose a probabilistic, time-aligned tensor decomposition model with count likelihood and \textit{smooth non-linear warping functions}, addressing the limitations of the prior works. See Appendix~\ref{appendix:extended_related_work} for an extended discussion of related work.

%% file: sections/model.tex
\input{sections/factorization_schema}
\section{Time-aligned Tensor Decomposition }
\label{section:model}
We now formalize our proposed probabilistic time-aligned tensor decomposition model (\tted).
Consider a third-order
tensor $\mathcal{X} \in \mathbb{N}^{K \times T\times N}$ that represents a spike count data set with $K$ recording trials of $N$ neurons binned into $T$ discrete time bins. %
We factorize the spike count data set, $\cali{X}$, into an interpretable \textit{low-rank tensor} $\cali{W}$ and an \textit{offset tensor} $\cali{O}$ that varies only along a subset of dimensions (neurons, trials or times).

Denoting the number of components (rank) in the decomposition as $R$, the low-rank tensor $\mathcal{W}$ can be written as, %
\begin{align}
    \mathcal{W} = \sum_{r=1}^R \bold{u}_{r}   \circ \bold{v}_r \circ \bold{w}_r \label{eq:cp}
\end{align}
 where $\circ$ represents vector outer product operation.
 Here $\bold{u}_r \in \bb{R}^K, \bold{v}_r \in \bb{R}^T \text{ and } \bold{w}_r \in \bb{R}^N$ are low-dimensional factors corresponding to the trial, time, and neuron dimensions, respectively. This is commonly known as the canonical polyadic (CP) decomposition. This decomposition implicitly assumes all trials share the same underlying temporal structure $\bold{v}_r$, modulated only by scalar trial factors $\bold{u}_r$. Therefore, it does not capture trial-to-trial temporal distortions inherent in spike data sets. To this end, we propose an expanded version of the low-rank decomposition below.

\textbf{Expanded low-rank decomposition} In our model, \tted, we relax the shared temporal assumption by replacing $\mathbf{v}_r$ with trial-specific temporal factors $\mathbf{v}_{kr}$. %
These factors represent the latent dynamics of the $k$-th trial evaluated in a shared, time-aligned space, which we refer to as \textit{aligned temporal factors}. The expanded low-rank tensor $\mathcal{W}$ is defined as:%

\begin{align}
    \mathcal{W} = \sum_{r=1}^R \underbrace{\left (\diag(\bold{u}_r) \begin{bmatrix}
    \bold{v}_{1r}^\top \\
    \cdots \\
    \bold{v}_{Kr}^\top
 \end{bmatrix} \right )}_{K \times T} \otimes \underbrace{\bold{w}_r}_{N} \label{eq:low-rank-composition}
\end{align}

\noindent
where $\diag$ represents the diagonal transformation of a vector into a matrix and $\otimes$ a matrix-vector outer product.
Equivalently, the tensor element at the index $k, t, n$, corresponding to the $k$-th trial, $t$-th time and $n$-th neuron, is $
    \mathcal{W}_{ktn} = \sum_{r=1}^R \bold{u}_{r, k} \bold{v}_{kr, t}  \bold{w}_{r, n}
$.
Note that in this expanded decomposition, we have $T \cdot (K-1)$ additional factors per component compared with the standard CP decomposition. However, as we will discuss in the Priors subsection below, we carefully constrain the factors by placing structured Bayesian priors
such that the factors are merely
warped realizations of an underlying continuous temporal function (see Figure~\ref{fig:tted_schema} B).
Stacking the column vectors $\{ \bold{u}_r, \bold{v}_{kr}, \bold{w}_r\}_r$ %
along all $R$ components we obtain $\bold{U} \in \bb{R}^{K \times R}$ trial factors,  $\{\bold{V}_k \in \bb{R}^{T \times R} \}_{k=1}^{K}$ \textit{aligned temporal} factors and neuron factors $\bold{W} \in \bb{R}^{N \times R}$. %

\textbf{Offset factors}
We seek to capture the baseline neural activity per neuron across all trials and times.  %
Similar to \citet{soulat2021probabilistic},
we include an offset vector $\bold{o} \in \bb{R}^{N}$. The resulting offset tensor becomes $\mathcal{O} = \bold{1}_K \circ \bold{1}_T \circ \bold{o}$ where $\bold{1}_{K}$ denotes a vector of all ones with the subscript representing its number of dimensions.
These offset factors isolate background activity, improving the interpretability
of the low-rank factors.

\textbf{Likelihood} To account for the count nature of spikes and other properties such as the  high variance-to-mean ratio in spike data sets,
we will work with the following negative binomial likelihood model \citep{soulat2021probabilistic,  nadew2024conditionallyconjugate, tao2024efficient}.
Conditional on the decomposition, $\mathcal{W}$ and $\mathcal{O}$, and a negative binomial dispersion parameter, $\xi$, we assume the likelihood of each spike count is independent. The likelihood of the spike count $\mathcal{X}_{ktn}$,
\begin{align}
    P(\X{ktn} &| \xi, \W{ktn}, \cO{ktn}) \nonumber \\
    &\hspace{-.6cm}= \text{NB}(\xi, p_{ktn}) = \frac{\Gamma(\xi + \X{ktn})}{\X{ktn}! \Gamma(\xi)} (1 - p_{ktn})^\xi p_{ktn}^{\X{ktn}} ,\label{eq:likelihood}
\end{align}
where $p_{ktn} = 1/(1 + \exp(-( {\W{ktn}} + {\cO{ktn}})))$ denotes the success probability and $\Gamma$ represents the gamma function. For brevity, we denote the summation of the factors as $\F{} = \W{} + \cO{}$.
While it is known that this likelihood model does not admit a conjugate prior, data-augmentation techniques such as P\'{o}lya-gamma (PG) augmentation \citep{polson2013bayesian, klami2015polya, nadew2024conditionallyconjugate} can be applied to restore (conditional) conjugacy to the model.
Following prior works, we introduce auxiliary PG random variables $\U{}$, with $\U{ktn} \sim \text{PG}(\xi + \X{ktn}, 0)$ corresponding to each observation.
The augmented likelihood w.r.t. $\F{ktn}$ can be written as:
\begin{align}
    P(\X{ktn} &| \xi, \W{ktn}, \cO{ktn}, \U{ktn} ) \nonumber \\
    &\propto \exp (-\frac{1}{2} \F{ktn}^2 \U{ktn}  + \F{ktn} (\frac{\X{ktn} - \xi}{2}) ) \nonumber \\%
    &\propto \exp({ - \frac{\U{ktn}}{2} ( \F{ktn} - \frac{\X{ktn} - \xi}{2 \U{ktn}})^2}) .\label{eq:augmented_likelihood}
\end{align}

Note that the augmentation results in a much simpler Gaussian density with respect to a pseudo observation $\frac{\X{ktn} - \xi}{2 \U{ktn}}$, mean $\F{ktn}$, and precision $\U{ktn}$. For further details on the augmentation, we refer the reader to
Appendix~\ref{appendix:augmented_likelihood}
and \citep{soulat2021probabilistic, nadew2024conditionallyconjugate}.

\subsection{Priors}
\label{subsection:priors}

The expanded decomposition in \eqref{eq:low-rank-composition} introduces per-trial temporal factors $\bold{v}_{kr}$ that are otherwise unconstrained, risking each trial being fit independently rather than sharing structure across time and trials. Our goal is to allow enough flexibility to capture trial-to-trial variability while still encouraging similarity across trials.
To address this, we incorporate: %
(1) a Gaussian process prior that encourages smoothness over time,
(2) a warping function that relates each trial's factors to a single shared temporal structure (see Figure~\ref{fig:tted_schema}B),
and
(3) sparsity-inducing priors on the trial and neuron factors that automatically select the effective rank.

\textbf{Time warping function}
Let $\omega(k,t)$ denote a \textit{warping function} defined over a %
trial index $k$ and time $t$.
This function warps trial times into an aligned time axis shared across all trials.
Inspired by a construction for non-stationary surrogate GPs in Bayesian optimization proposed by \citet{snoek2014input},
we propose a non-linear time warping function that translates times from the trial-specific times into a shared time across trials.
This translation can potentially be used to  account for shifts, compressions, and stretches of the trial times to effectively handle trial-to-trial variability.
See Figure~\ref{fig:tted_schema}A for examples from the class of warping functions we propose. Compressions and stretches are captured through non-unitary derivatives ($d\omega/dt > 1$ and $< 1$
respectively).

Ideally, a time-warping function should be bijective and monotonically increasing.
Due to its desirable properties---bijective mapping, bounded support, and expressiveness---\citet{snoek2014input} proposed the cumulative distribution function of the beta distribution (BetaCDF) as a class of warping functions for non-stationary GPs in Bayesian optimization.
With only two shape parameters, the BetaCDF captures a rich family of non-linear warping functions, defined over the normalized input domain $[0,1]$.
While this CDF is available in closed form, it involves special functions, such as the incomplete beta function, that make optimizing its parameters difficult.

We therefore instead propose to use the CDF of the Kumaraswamy distribution, a comparatively expressive, computationally tractable alternative \citep{kumaraswamy1980generalized}.
Both CDFs, however, are pinned to fixed endpoints, $\omega(k,0) = 0$ and $\omega(k,T_k-1) = 1$ for every trial, and thus they cannot represent trials that start and/or end at different times than the others.
Notably, it is common practice to start and end recordings with resting state activity.
For some experiments, external cues may be known that correlate with, but do not precisely determine, the start and end time of the neural dynamics of interest.

To capture such timing shifts independently of the non-linear distortions,
we augment the warping function
with an additive shift parameter $c_k$.
Combining these, we define our warping function as:
\begin{align}
    \omega(k,t) &= \text{Kumaraswamy-CDF}(t/(T_k-1); a_k, b_k) + c_k \nonumber \\
    &= \underbrace{1 - \left (1 - \left (\frac{t}{T_k-1}\right)^{a_k}\right)^{b_k}}_{\text{non-linear distortion}} + \underbrace{c_k}_{\text{shift}}, \label{eq: warping_function} %
\end{align}

    \noindent
where $a_k, b_k > 0$ are shape parameters of the Kumaraswamy distribution and $t/(T_k-1)$ normalizes trial time $t \in \{0, \dots, T_k-1\}$ to $[0,1]$, and $c_k \in (-c_{\max}, c_{\max})$ is a bounded shift. In practice, we set $c_{\max} = 0.5$ as a flexible default: since aligned time is normalized to the trial length, any two trials can then be shifted relative to each other by up to $2c_{\max} = 1$, i.e., the full length of a trial.

For a trial $k$ with $a_k = b_k = 1$ and $c_k = 0$, the warping function $\omega(k,t)$ reduces to the identity mapping $t/(T_k-1)$. To anchor the aligned time axis, we hold the warping parameters of one reference trial fixed while updating those of the remaining trials. To avoid biasing the alignment toward any single trial, the reference trial is redrawn uniformly at random at each update.

In contrast to previous tensor methods, \ul{\textit{our method couples the temporal factors together}}. This has several advantages:
(1) our method accounts for correlations across time, i.e., factors closer in time are highly correlated;
(2) our method naturally admits the application of a warping function, which can be directly learned along with latent factors; we note this is not the case in \citet{williams2020combining}'s \tstd, as optimization of the warping function is loosely coupled to the factors due to a non-differentiable loss function; and
(3) our method pools information across trials, since the temporal factors of all trials are evaluations of the same functions at warped times, making them robust to noise in individual trials.

\textbf{Smooth \textit{aligned temporal} functions} Unlike the standard tensor decomposition model, we impose smoothness along the time axis via a Gaussian process prior. In particular, for each component $r$, we define a function $f_r$ over the pair of trial index and time point, $(k, t)$, as an input: $f_r(k,t): (\mathbb{Z}^+, \mathbb{R}^+) \mapsto \mathbb{R}$.
The \textit{aligned} temporal factors $\bold{V}_{ktr}$ correspond to a point $f_r(k,t)$ in the function.
To encourage smoothness across \textit{(aligned)} time, we place independent zero-mean Gaussian process priors on the functions $\{f_r\}_{r=1}^R$ %
,
\begin{align}
    &\{f_r(k,t)\}_{r=1}^R \sim \prod_{r=1}^R \mathcal{GP} (f_r(k,t)| \bold{0}, C_r(\omega(k, t), \omega(k', t'))) \nonumber \\
    &\qquad \Rightarrow P(\{ \bold{V}_k\}_{k=1}^{K} | \bs{\theta}, \omega) = \prod_{r=1}^R \mathcal{N}(\{\bold{V}_{ktr} \}_{k,t}| \bold{0}, \bold{K}_r), %
    \label{eq:gp-prior}
\end{align}
where the kernel function $C_r(\omega(k, t), \omega(k', t'))$ denotes the covariance between two pairs of factors $(k,t)$ and $(k', t')$ for the $r$-th component. This implies that any finite set of points $\{\bold{V}_{ktr} \}_{k,t}$ follows a multivariate Gaussian distribution with zero-mean and covariance $\bold{K}_r$ induced by $C_r$. We denote the hyperparameters of all kernels $\{C_r\}_{r=1}^R$ by $\bs{\theta}$.

We choose a Mat\'{e}rn-$\frac{3}{2}$ kernel for each $C_r(\cdot, \cdot)$. It admits an equivalent state-space representation \citep{hartikainen2010kalman}, which we exploit for efficient inference.

\textbf{Priors on remaining factors} %
The number of components $R$ is typically unknown a priori, and manually selecting it risks under- or overfitting. We therefore place priors that automatically shrink redundant components, yielding a concise representation without an explicit search.
For each row of the trial factors $\bold{U}_k$ and each row of the neuron factors $\bold{W}_n$,
we place a zero-mean Gaussian distribution with a shared diagonal precision matrix. %
Following \citet{soulat2021probabilistic}, we place an \textit{automatic relevance determination prior} on the precision matrix shared across the factors, effectively reducing the rank of $\cali{W}$ to a concise representation.
Conditional on the shared precision, denoted $\bs{\lambda} \in \bb{R}_{+}^{R}$ and shared by the trial and neuron factors,
\begin{align*}
    P(\bold{U}_k | &\bs{\lambda})
        = \cali{N}(\bold{U}_k \,|\, \bold{0}, \diag(\bs{\lambda}^{-1}) ) \\ P(\bold{W}_n | &\bs{\lambda})
        = \cali{N}(\bold{W}_n \,|\, \bold{0}, \diag(\bs{\lambda}^{-1})),
\end{align*}
where $P(\bs{\lambda}_{r}) = \Gamma(\bs{\lambda}_{r} \,|\, \alpha_0, \beta_0)$.
Similarly, for the offset factors, we place an independent zero-mean Gaussian distribution with a shared precision $\lambda_o$ drawn from a gamma distribution,
\begin{align*}
    P(\bold{o} | \lambda_o) = \prod_{n=1}^N \cali{N}(\bold{o}_n | 0, \lambda_o^{-1}), \quad  P(\lambda_o) = \Gamma(\lambda_o \,|\, \alpha_0, \beta_0).
\end{align*}

Combining the prior distributions and denoting $\bold{Z}=\{\bold{U}, \{\bold{V}_k \}, \bold{W}, \bold{o}, \bs{\lambda}, \lambda_o, \U{} \}$, the joint distribution of all variables in the \tted\ model can be written as,
\begin{align}
    P(\X{}, &\bold{Z}, \xi, \bs{\theta}, \omega ) =  P(\X{}| \bold{Z}, \xi) P(\bold{Z} | \omega, \bs{\theta}) \nonumber %
\end{align}
    where the prior distribution is given by
\begin{align}
    &\hspace{0cm} P(\bold{Z} | \omega, \bs{\theta}) \nonumber \\
    &=
    P(\{\bold{V}_k\}_{k=1}^{K} | \boldsymbol{\theta}, \omega)
    \prod_{k=1}^{K} P(\bold{U}_k | \bs{\lambda}) \nonumber \\
    &\qquad \times
    \prod_{n=1}^{N} P(\bold{W}_n | \bs{\lambda})
    P(\bold{o}_n| \lambda_o) \nonumber \\
    &
    \qquad \times \prod_{r=1}^{R} P(\bs{\lambda}_{r})
    \prod_{k,t,n} P(\U{ktn}) P(\lambda_o). %
    \label{eq:joint_prior}
\end{align}
We treat $\bs{\theta}$ and all parameters of the warping function $\omega$: $\{ a_k, b_k, c_k\}$ as model parameters. Figure~\ref{fig:graphical_model} in the appendix shows the resulting graphical model.

Given this joint distribution, there is no analytical means to compute the joint posterior distribution, $P(\bold{Z}| \X{}, \xi, \bs{\theta}, \omega)$, over all variables. However, with the augmented Gaussian likelihood in \eqref{eq:augmented_likelihood}, the conditional posteriors of our model variables are indeed available in closed form, resulting in a \textit{conditionally conjugate} model. In the next section, leveraging the conjugacy, we develop an efficient variational inference algorithm to infer the posterior distribution for our \tted\ model.  %

%% file: sections/factorization_schema.tex
\begin{figure*}[t]
    \centering
    \includegraphics[width=0.90\linewidth]{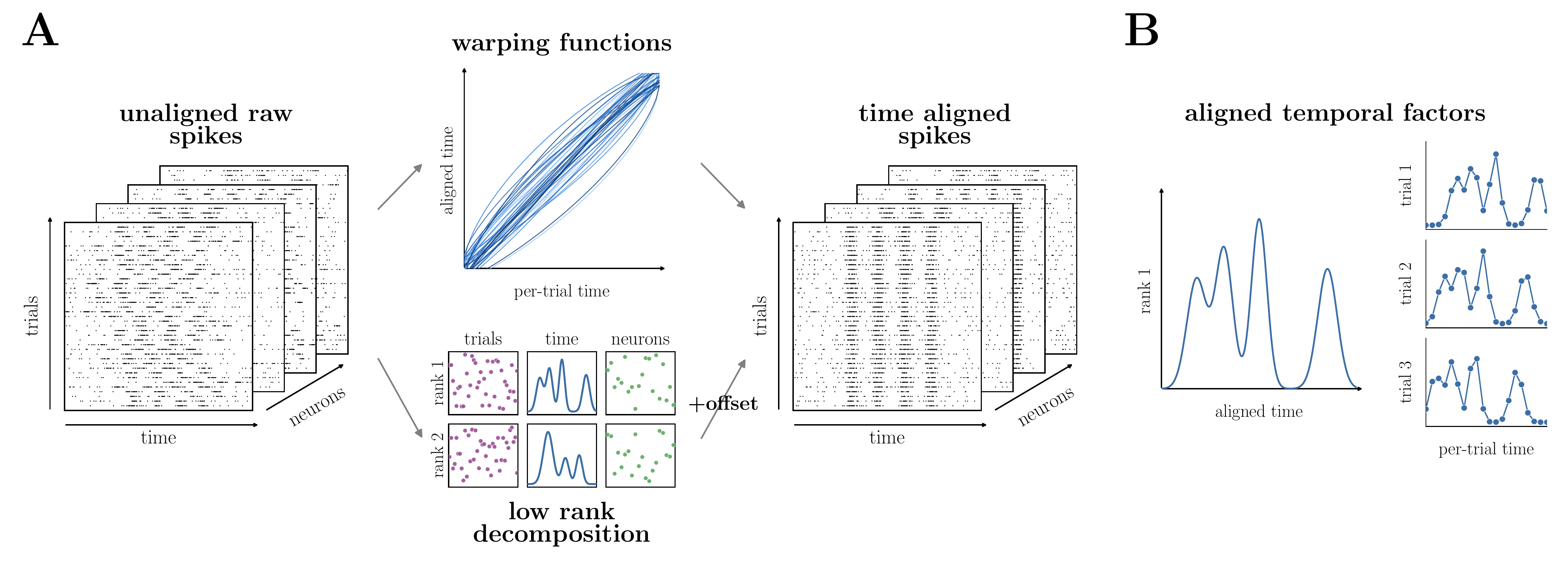}
    \caption{%
    \textbf{A} Overview of our proposed \tted\ with a (synthetic) example  unaligned raw spike tensor and its time-aligned decomposition.
    Unaligned raw spike counts recorded across repeated trials (left) are decomposed into low-rank, time-aligned factors (bottom), with time-warping functions (top) mapping each trial's time to a shared aligned time (right).
    \textbf{B} The rank-1 temporal factor in aligned time (left), and its per-trial realizations for three example trials (right), are each obtained by evaluating the function at the  warped times per trial.
    }
    \label{fig:tted_schema}
\end{figure*}

%% file: sections/inference.tex
\section{Inference}
\label{section:inference}

The goal of variational inference is to approximate the joint posterior distribution using a factorized family of distributions.
We begin by specifying this variational family for the \tted\ model and develop an efficient inference algorithm
(see Appendix~\ref{appendix:subsec:inference_algorithm} for details)
based on closed-form updates.

\textbf{Variational family}
We consider the following factorization for our variational distribution:
\begin{align*}
    q(\bold{Z}) &=  q(\bold{U})  q(\{\bold{V}_k\})
    q(\bold{W}) q(\bold{o}) q(\bs{\lambda})
    q(\lambda_o) q(\U{}).
\end{align*}
Similar to \citet{soulat2021probabilistic}, we assume that marginals for latent factors factorize along the different dimensions (trial, time, and neuron).
In contrast, however, for our new construction of \textit{aligned} temporal factors, $\{\bold{V}_k\}$,
we introduce the coupling along the time, trial, and rank dimensions.
This formulation preserves smoothness along the temporal axis while also capturing correlations shared across all trials.

\textbf{Objective} Using this variational family, we maximize the lower bound of the marginal log-likelihood, $\log P(\X{})$, also known as evidence lower bound (ELBO),
\begin{align}
    \hspace{-.2cm} \log P(\!\X{}) \geq \E[q]{ \log P(\!\X{} |  \bold{Z}, \xi)}\! -\! \KL{q(\bold{Z}) || P(\bold{Z} | \omega, \bs{\theta})}\! =:\! \mathcal{L},  \label{eq:elbo}
\end{align}
where $\KL{\cdot}$ denotes the Kullback-Leibler divergence. In this work, we adopt a two-step algorithm called variational expectation-maximization (vEM) \citep[Ch. 10]{bishop2006pattern} to optimize our variational distributions.

\textbf{Expectation step} In the expectation step, we cycle through all variables in $\bold{Z}$ and update their variational distributions. For $\bold{Z}_i \in \bold{Z}$, we optimize its distribution $q(\bold{Z}_i)$, while keeping the remaining distributions in the family fixed. Using the well-known mean-field equation \citep[Chapter 10.1]{bishop2006pattern}, the optimal variational distribution for $\bold{Z}_i$ is:
\begin{align}
    \hspace{-.2cm} q^*(\bold{Z}_i) \propto \exp\{\E[q(-\bold{Z}_i)]{\log P(\X{}, \bold{Z}, \xi, \bs{\theta}, \omega)} \}, \label{eq: mean_field}
\end{align}
where $q(-\bold{Z}_i)$ denotes the product of all factors in the family except $\bold{Z}_i$.
Using the conditional conjugacy in the model, we derive closed-form solutions for these updates for each model variable.
All necessary details on the derivations are included in Appendix~\ref{appendix:variational_updates}.
Here in the main text, we include the important updates on the latent factors.

\textbf{Updating aligned temporal factors } $q^*(\{\bold{V}_{k} \})$
Using the independent Gaussian process priors on the temporal factors in \eqref{eq:gp-prior} and the Gaussian augmented likelihood in \eqref{eq:augmented_likelihood}, the optimal variational distribution takes the form of a multivariate Gaussian distribution.
However, this na\"ive solution to the mean-field equation \eqref{eq: mean_field}
incurs a prohibitive cost of $\cali{O}((KTR)^3)$ as it involves $KTR$ coupled variables across $K$ trials, $T$ time steps, and tensor rank $R$.
To address this, we appeal to the state-space formalism of Gaussian processes to derive a significantly more efficient update rule. By linearizing computation along both trial and time axes, we reduce the overall complexity to $\cali{O}(KTR^3)$.

\subsection{Fast linearized updates via dual representation}
\textbf{From GPs to state spaces} Although the GP functions in Eqn.~\eqref{eq:gp-prior} are defined on a pair of indices, the trial $k$ and time $t$, conditional on the warping function and kernel hyperparameters, they are effectively one-dimensional functions of time: each trial time $(k,t)$ is translated into a trial-agnostic \textit{aligned time} $\hat{t} = \omega(k,t)$. One-dimensional Gaussian processes with a Mat\'{e}rn kernel, such as our Mat\'{e}rn-$\frac{3}{2}$ kernel, admit a dual representation as solutions to linear stochastic differential equations (SDEs), which can be discretized into an equivalent state-space model whose state is the function value and its time derivative \citep{hartikainen2010kalman}. Arranging the $KT$ temporal factors of each component in ascending order of their aligned times, we obtain a linear-Gaussian state-space chain with closed-form transition and process noise matrices, and we stack the $R$ independent chains into a single state-space model with state $\bold{f}_z$ at the $z$-th aligned time (see Appendix~\ref{appendix:state_space_construction} for the construction).

\textbf{Variational update} Using \eqref{eq: mean_field}, we recognize the optimal update of the states as a Gaussian likelihood of pseudo-observations (Appendix~\ref{appendix:variational_updates}). Therefore, we can apply the standard Kalman filter \citep{kalman1960new} and the Rauch--Tung--Striebel smoother \citep{rauch1965maximum} to obtain the marginal posterior at each point, $q(\bold{f}_z)$, in linear time. Although $q(\bold{f})$ is a joint distribution across time, its marginal moments are sufficient, since all other variational updates require only marginal expectations.

\textbf{Maximization step} In this step, we maximize the ELBO \eqref{eq:elbo} w.r.t.~the negative binomial dispersion parameter $\xi$ using the moment-matching technique of \citet[Appendix A-B]{soulat2021probabilistic}. For the warping parameters $ \{ a_k, b_k, c_k \}$, and the Gaussian process hyperparameters $\bs{\theta}$, we used an Adam optimizer \citep{kingma2014adam} with a learning rate of $10^{-2}$.

\textbf{Identifiability and warm initialization} Timing variability can be explained either by the warps or by additional latent components. We therefore warm-initialize the updates by first fitting the trial-averaged activity, with the trial factors fixed to one and the warps to the identity, and then fit all parameters jointly (Algorithm~\ref{alg:vem} in Appendix~\ref{appendix:subsec:inference_algorithm}).

%% file: sections/experiments.tex
\newcommand{\fitlegend}{{\setlength{\tabcolsep}{4pt}\renewcommand{\arraystretch}{0.9}%
    \begin{tabular}{@{}ll@{}}
    \includegraphics[scale=0.55,trim=55 2 308 2,clip]{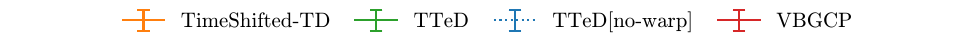} &
    \includegraphics[scale=0.55,trim=167 2 241 2,clip]{figures/test_legend.pdf}\\
    \includegraphics[scale=0.55,trim=234 2 134 2,clip]{figures/test_legend.pdf} &
    \includegraphics[scale=0.55,trim=341 2 57 2,clip]{figures/test_legend.pdf}
    \end{tabular}}}

\section{Experiments}

We evaluate \tted\ against baselines on synthetic data sets with known ground-truth warps and components and on four real-world neural recording data sets spanning different animals, brain regions, and behavioral tasks.\footnote{Our code is available at \url{https://github.com/yididiyan/tted}.}
We highlight the main results on the synthetic data and on two of the real-world data sets here, with the inferred alignment shown for rat OFC, and report the remaining experiments (rat motor cortex and mouse olfaction) and further details in Appendix~\ref{appendix:section:experiments}.

\textbf{Baselines and ablations}
We compare \tted\ with the two closest tensor decomposition methods: VBGCP \citep{soulat2021probabilistic}\footnote{\url{https://github.com/hugosou/vbgcp}}, a probabilistic tensor decomposition for spike counts that does not align trials, and \tstd\ \citep{williams2020combining}\footnote{\url{https://github.com/neurostatslab/tensortools}}, a prior tensor decomposition that incorporates time warping. \tstd\ learns a separate shift for each trial and component. %
To isolate the contribution of the warping function, we also fitted three restricted variants of \tted: \texttt{TTeD[no-warp]}, which fixes the warps to the identity; \texttt{TTeD[shift]}, which learns only the shift $c_k$; and \texttt{TTeD[kumaraswamy]}, which learns only the Kumaraswamy shape parameters $a_k, b_k$ (see Table~\ref{table:ablation:baselines} for details).

\textbf{Metrics}
We compare the methods quantitatively with three metrics (see Appendix~\ref{appendix:section:evaluation_metrics} for details): variance explained (VE), Poisson deviance explained (DE),
and log predictive density (LPD) on  held-out sets. Since \tstd\ is fitted with a square loss and has no likelihood, we report only its VE and DE. In the main text, we report DE and VE; the LPD results are in Appendix~\ref{appendix:section:results}. We additionally assess recovered alignment qualitatively via raster plots before and after alignment.
\subsection{Synthetic Experiments}
\label{section:experiments:synthetic}

We first validate \tted\ on two generated data sets with two components each ($R = 2$), one with trial-specific warps and one with identity warps (Appendix~\ref{appendix:section:synthetic}). On the warped data, \tted\ attains a better held-out fit than VBGCP and \texttt{TTeD[no-warp]} from the true rank $R = 2$ onward, and ARD retains only the two ground-truth components out of $R = 9$, whereas \texttt{TTeD[no-warp]} retains six to account for the timing variability and \tstd, which has no rank selection, uses all nine. This highlights that \tted\ learns a succinct representation that is robust to trial-to-trial timing noise. On the identity-warp data, \tted\ matches \texttt{TTeD[no-warp]}, indicating that the warps do not introduce spurious distortions when the trials are already aligned. Finally, the state-space formulation makes each iteration of \tted\ $10$--$952\times$ faster than its batch-GP counterpart, underscoring the importance of the linear-time updates.

\subsection{Real-World Experiments}
\label{sec:experiment:real_world}
We next apply \tted\ to four neural data sets in which the timing of the neural responses varies across trials. We present rat OFC and primate motor cortex below. Appendix~\ref{appendix:subsec:ablation_studies} reports the warping ablations on all data sets. On each data set, we compare the held-out fit of all methods and visualize the inferred alignment. We used the preprocessed data segments provided with the \textit{affinewarp} implementation \citep{williams2020discovering}\footnote{\url{https://github.com/ahwillia/affinewarp}}.

\textbf{Rat OFC} This data set contains recordings from the orbitofrontal cortex of rats performing an odor-guided decision task \citep{uchida2016single,kepecs2008neural}. On each trial, the subject pokes its nose into the odor port and waits for a release of the odor mixture at variable delays, perceives it, and pokes out. These variable delays cause temporal misalignment across repeated trials. The times of the task events are recorded on each trial, including odor-port exit (odor out), water-port entry (water in), and water-valve opening (water on). These event times are not used for fitting. We use them only to evaluate the inferred alignment, by mapping each event into the aligned time of each trial and measuring its spread across trials. In total, the recording includes $N = 15$ neurons and $K = 308$ trials. We binned the spikes into $T = 600$ time bins (bin width of 10\,ms, spanning a 6\,s window from odor-port entry).

\textbf{Primate motor cortex} This data set contains recordings from pre-/motor cortex of a macaque during a center-out delayed reaching task \citep{gilja2012high} with $N = 96$ units (neurons)
and $K = 410$ trials, binned into $T = 50$ time bins (bin width of 10\,ms), spanning $-400$ to $+100$\,ms around the go cue. Variability in preparation, reaction, and execution times causes temporal distortion across trials.

\textbf{Setup}
We held out 30\% of the entries of the spike-count tensor uniformly at random, fitted each method to the remaining 70\% with (maximum) ranks $R \in \{1,3,5,7,9\}$, and repeated this procedure 10 times, each with a different random held-out set and initialization. For a fair comparison, \tted\ and \tstd\ used the same maximum shift, $c_{\max} = 0.5$. We compute all metrics on the held-out test entries and report their mean and standard error across the 10 repetitions. To visualize the effect of the warps, we translate the raw spike times and the task events via the inferred warping functions. We show rasters of the five neurons with the highest spike counts, from the first repetition. For these alignments, \tted\ and \texttt{TTeD[shift]} use a maximum rank of $R = 9$ and \tstd\ uses $R = 1$, the only rank at which it learns a single shift per trial.

\begin{figure}[!t]
    \centering
    \begin{subfigure}[t]{0.49\linewidth}
        \centering
        \includegraphics[width=\linewidth]{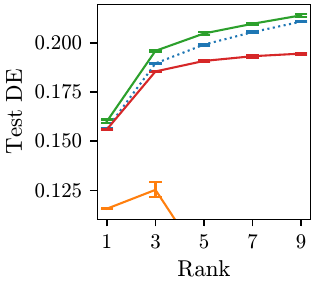}\\
        \includegraphics[width=\linewidth]{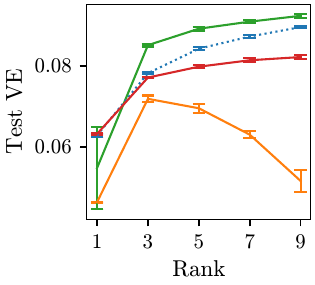}
        \caption{Rat OFC}\label{fig:main:de:ofc}
    \end{subfigure}\hfill
    \begin{subfigure}[t]{0.49\linewidth}
        \centering
        \includegraphics[width=\linewidth]{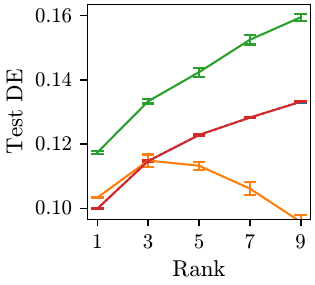}\\
        \includegraphics[width=\linewidth]{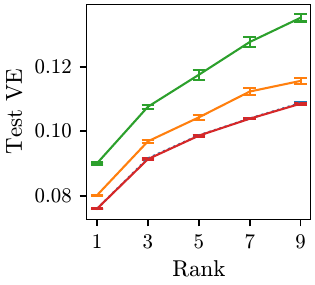}
        \caption{Primate motor cortex}\label{fig:main:de:primate}
    \end{subfigure}\\[2pt]
    \fitlegend
    \caption{\textbf{Held-out fit.} Test DE (top) and VE (bottom) across ranks for (a) rat OFC and (b) primate motor cortex, mean $\pm$ standard error over 10 repetitions.}
    \label{fig:heldout}
\end{figure}

\begin{figure}[!t]
    \centering
    \includegraphics[width=\linewidth]{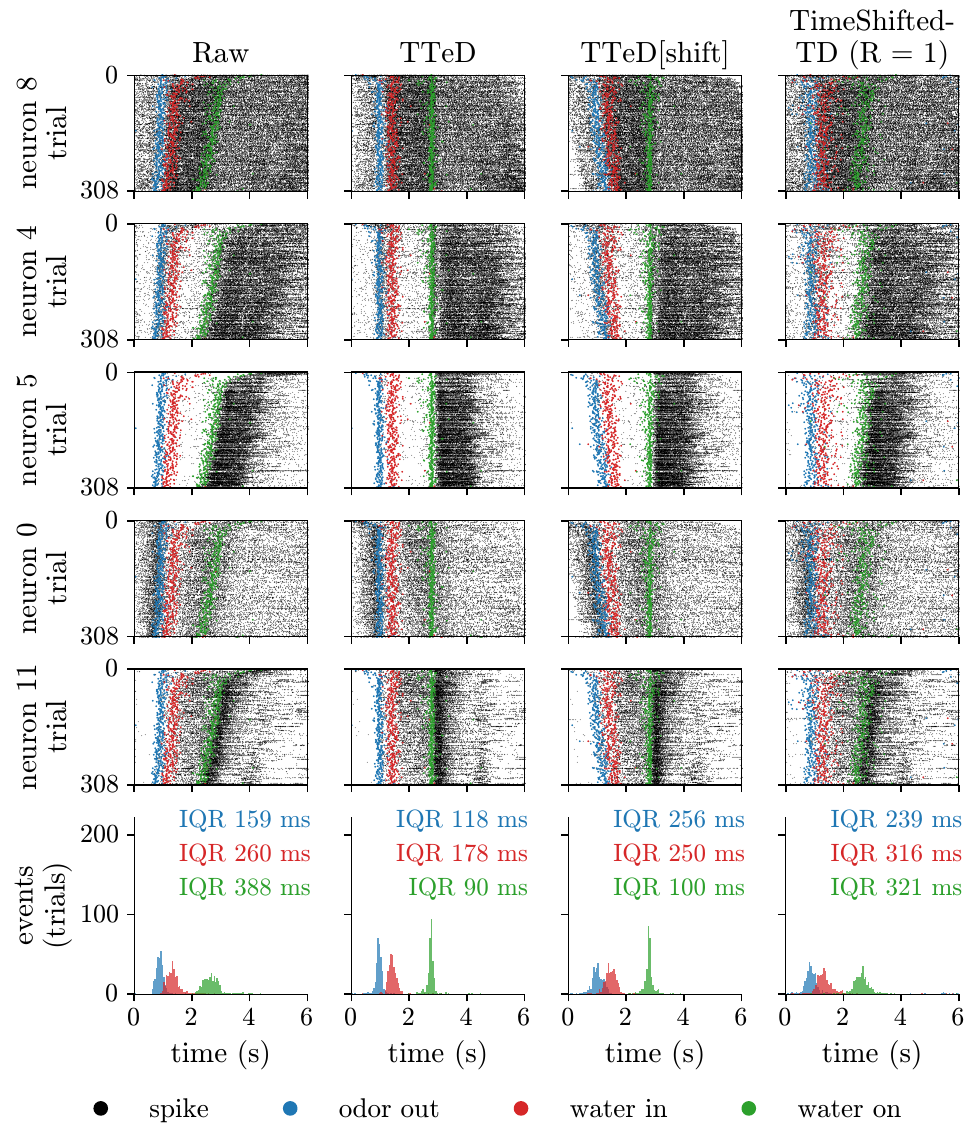}
    \caption{\textbf{Rat OFC: alignment.} Spike rasters of the five neurons with the highest spike counts, in raw time and in the aligned time of each method. Markers show the ``odor out'', ``water in'', and ``water on'' events of each trial; the bottom panels show their spread across trials.}
    \label{fig:OFC:spiketrains}
\end{figure}

\paragraph{Rat OFC results.}\label{section:experiments:ofc}

\textbf{Alignment} Figure~\ref{fig:OFC:spiketrains} shows spike rasters of five neurons, with the times of three task events (odor out, water in, and water on) overlaid on each trial. In the raw data, the events are spread across trials along with the neural responses locked to them. After alignment with \tted, both the events and the responses line up across trials: the interquartile range (IQR) of the event times shrinks from 159 to 118\,ms (odor out), 260 to 178\,ms (water in), and 388 to 90\,ms (water on). \texttt{TTeD[shift]} also concentrates the water-on event (IQR 100\,ms) but widens the spread of the odor-out event (256\,ms), since a single shift per trial cannot simultaneously align events whose relative timing varies across trials. \tstd, which at $R = 1$ likewise learns a single shift per trial, widens the spread of the first two events (239 and 316\,ms) and only slightly concentrates the third (321\,ms). This suggests that the non-linear warping functions of \tted\ help align all three events.

\textbf{Held-out fit} Figure~\ref{fig:main:de:ofc} shows that \tted\ attains the highest test DE and VE for ranks $R \geq 3$. \texttt{TTeD[no-warp]} lies between \tted\ and VBGCP, and thus the gain over VBGCP comes partly from the smoothness prior and partly from the warping functions. The test DE and VE of \tstd\ decrease for $R > 3$ while its train VE keeps increasing (Figure~\ref{fig:appendix:ofc:rank_metrics} in Appendix~\ref{appendix:section:ofc}), indicating overfitting.

\paragraph{Primate motor cortex results.}\label{section:experiments:primate}

In Figure~\ref{fig:main:de:primate}, \tted\ attains the highest test DE and VE at every rank, while \texttt{TTeD[no-warp]} overlaps VBGCP, and thus the gain of \tted\ comes from the warping functions. The test DE of \tstd\ decreases for $R > 3$ even though its test VE keeps increasing. Appendix~\ref{appendix:section:primate:population} shows the inferred alignment, which recovers sharp oscillations that are averaged out by the trial-to-trial timing variability in the raw data.

%% file: sections/appendix.tex
\let\apxOrigSection\section
\let\apxOrigSubsection\subsection
\let\apxOrigSubsubsection\subsubsection
\renewcommand{\section}{\FloatBarrier\apxOrigSection}
\renewcommand{\subsection}{\FloatBarrier\apxOrigSubsection}
\renewcommand{\subsubsection}{\FloatBarrier\apxOrigSubsubsection}

\section*{Table of Contents}

\begin{enumerate}[label=\Alph*.]
    \item Extended Related Work
    \item Experiment Results and Details
    \item State Space Construction for Aligned
Temporal Factors
    \item Variational Updates
\end{enumerate}

\input{sections/appendix/extended_related_work}
\input{sections/appendix/additional_experiments}

\input{sections/appendix/state_space_construction}

\input{sections/appendix/updates}

%% file: sections/appendix/extended_related_work.tex
\section{Extended Related Work} \label{appendix:extended_related_work}

\textbf{Tensor decomposition of neural data} Tensor decomposition (TD) factorizes a multi-way array into a sum of low-rank components \citep{kolda2009tensor}. When applied to recordings along the trial, time, and neuron dimensions, it disentangles the variability in neural responses along each dimension \citep{onken2016using, williams2018unsupervised}.
Subsequent developments have focused primarily on improving the observation model. For example, VBGCP \citep{soulat2021probabilistic} adopts a Bayesian formulation with a negative binomial likelihood that accommodates the discrete, over-dispersed nature of spike counts, together with automatic relevance determination priors to select the number of components.
Despite this progress, the existing approaches treat the time axis similar to the trial and neuron axes.
Consequently, they neither exploit temporal correlations in the data nor account for temporal misalignment across trials.
In contrast, smooth and functional TD methods impose continuous priors on one or more tensor axes \citep{yokota2016smooth, imaizumi2017tensor, fang2022bayesian}, and recent extensions accommodate observations recorded at irregular times \citep{larsen2024tensor}, including binary and count data \citep{tang2026tensor}.
However, these methods assume that the observation times are known a priori. In our context, the timing of each trial is latent and must be inferred from the data itself.
Our \tted\ builds on the Bayesian formulation of \citet{soulat2021probabilistic}'s VBGCP, couples the temporal factors across trials through a smooth Gaussian process prior, and simultaneously aligns trials via time warping functions.

\textbf{Time warping and trial alignment} Aligning temporal signals is a long-standing problem in time-series analysis. A classical approach, dynamic time warping (DTW) \citep{sakoe1978dynamic}, aligns two discrete signals by using dynamic programming to find an optimal path through a grid constructed from their observations. However, DTW permits arbitrary local jumps in this path, which can yield unrealistic alignments and, when noise levels are high, misattribute noise to temporal distortion. Functional data registration addresses this limitation with smooth, continuous warping functions \citep{kokoszka2017introduction, matuk2022bayesian}.
In neuroscience, these ideas have been adapted to align neural activity across trials.
\citet{williams2020discovering} proposed \textit{affinewarp}, an unsupervised method that learns a time-warping function per trial, together with a template shared across trials, directly on the raw spike times. The warping functions are chosen from a set of function classes, such as shift, linear, and piecewise-linear.
While the piecewise-linear class can capture more complex distortions, it requires selecting the number and location of knots, a combinatorial problem prone to overfitting.
The template and the warping functions are learned via random search over these configurations, which does not scale and makes model selection cumbersome.
Furthermore, learning a template and a warping function implicitly assumes that trials differ only in their timing and thus ignores amplitude variability across trials.
\tstd\ \citep{williams2020combining} extends \textit{affinewarp} from aligning the observations to aligning a latent representation by integrating shift-only warping into tensor decomposition. However, it inherits the random-search inference of \textit{affinewarp}, together with its model selection burden and tendency to overfit.

Beyond tensor decomposition, \citet{duncker2018temporal} proposed a time-warping method for aligning trials in a factor analysis model, using a two-layer Gaussian process in which the first layer aligns time across trials and the second learns the hidden temporal structure. The main limitation of this approach is that it does not enforce monotonicity of the warping functions, and without this constraint it can learn invalid time warpings. In addition, the intractability of the two-layer Gaussian process requires a sparse inducing-point approximation. %
In contrast, \tted\ warps the inputs of the Gaussian process functions underlying the temporal factors, so that the alignment and the temporal correlations are learned jointly. \tted's warping functions are interpretable and monotonic by construction.
Finally, \tted\ does not approximate the temporal Gaussian process with inducing points but learns from all observations, avoiding the loss of accuracy due to the choice of the number and location of inducing points.

\textbf{Linear-time Gaussian processes and input warping} Gaussian processes (GPs) are a flexible class of non-parametric models \citep{rasmussen2006gaussian}.
Despite their wide application, inference in standard GP models incurs cubic complexity with respect to the number of data points, limiting their scalability to large data sets.
Prior works have addressed this issue through inducing-point \citep{titsias2009variational} and nearest-neighbor \citep{katzfuss2022scaled} approximations. In parallel, state-space formulations of GPs have been developed for one-dimensional inputs, such as time series, and specific kernel families, such as Mat\'{e}rn kernels \citep{hartikainen2010kalman, sarkka2012infinite}.
This \textit{dual parameterization} of GPs as state-space models enables exact linear-time inference via standard Kalman filtering and smoothing algorithms \citep{hartikainen2010kalman, chang2020fast}. Separately, \citet{snoek2014input} learn a bijective input warping based on the cumulative distribution function of the beta distribution to model non-stationary functions in Bayesian optimization.
While state-space GPs and input warping have primarily been applied to temporal regression and Bayesian optimization, respectively, our \tted\ couples them to align latent functions across trials within a tensor decomposition. To the best of our knowledge, this work is the first to propose warped state-space GPs in a tensor decomposition.

%% file: sections/appendix/additional_experiments.tex
\section{Experiment Results and Details}
\label{appendix:section:experiments}

\subsection{Data Sets}
\label{appendix:section:datasets}
Table~\ref{tab:dataset_summary} summarizes the synthetic and real-world data sets used in our experiments.

\begin{center}
    \begin{tabular}{lrrrr}
        \toprule
        \textbf{Data set} & \textbf{Trial length} & \textbf{Bin width} & \textbf{Trials} & \textbf{Neurons} \\
        \midrule
        Synthetic (warped) & 200 bins$^\ddagger$ & -- & 10 & 100 \\
        Synthetic (identity warps) & 200 bins$^\ddagger$ & -- & 10 & 100 \\
        \midrule
        OFC$^\dagger$               & 6000\,ms    & 10\,ms & 308  & 15 \\
        Rat Motor Cortex$^\dagger$ & 2000\,ms & 10\,ms & 1266 & 30 \\
        Primate Motor Cortex$^\dagger$& 500\,ms  & 10\,ms & 410  & 96 \\
        Olfaction$^\dagger$ & 500\,ms & 3.85\,ms & 45 & 30 \\
        \bottomrule
    \end{tabular}
    \captionof{table}{\textbf{Data Set Statistics.} Trial length, bin width, and data set size for each experiment. $\dagger$ - we used segments of the data set preprocessed in \texttt{https://github.com/ahwillia/affinewarp}; $\ddagger$ - synthetic data sets have $T = 200$ time bins on a normalized time axis $[0, 1]$.
}\label{tab:dataset_summary}
\end{center}

\label{appendix:section:results}

\subsection{Synthetic Experiments}
\label{appendix:section:synthetic}
This section details the synthetic experiments summarized in the main paper.

We generated two synthetic data sets with the same latent factors, one with non-identity warps and one with identity warps (aligned trials).

\textbf{Data set}
We generated a synthetic spike count tensor with $N = 100$ neurons, $T = 200$ time steps, and $K = 10$ trials with two components ($R = 2$). Each temporal function $f_r$ was a Gaussian curve with standard deviation $0.1$, mean-centred across time, which peaked at $t = 0.5$ for the first component and at trial onset ($t = 0$) for the second. To warp each trial, we sampled its warping function $\omega(k,t)$ \eqref{eq: warping_function} and evaluated the temporal functions at the warped times, $\bold{V}_{ktr} = f_r(\omega(k,t))$, on $T$ evenly spaced points in $[0, 1]$. The shape parameters $a_k, b_k \in [0.5, 1.25]$ stretched and compressed the trials, and we drew the shifts $c_k$ from $\mathcal{U}(-0.2, 0.2)$. The first trial served as the reference ($a_1 = b_1 = 1$, $c_1 = 0$). For the second data set, we set all warps to the identity ($a_k = b_k = 1$, $c_k = 0$ for all $k$). The trial factors of the two components were linear functions across trials, one rising from 0 to 1 and the other falling from 1 to 0. We drew the neuron factors from $\mathcal{N}(0, 2^2)$ and the neuron offsets from $\mathcal{U}[0, 0.1]$. Finally, we sampled spike counts from the negative binomial likelihood \eqref{eq:likelihood} with dispersion $\xi = 80$. %

\textbf{Setup}
To measure the quality of the fits, for each data set, we held out 30\% of the spike counts uniformly at random and fitted \tted, its ablations, and the baselines to the remaining 70\%, with (maximum) ranks $R \in \{1, 2, 3, 5, 7, 9\}$. We repeated this procedure 10 times, each with a different random held-out set and initialization. In addition to the held-out metrics, we compared the latent structure recovered by each model with the ground truth, matching the components of an $R = 9$ fit, seven more than the ground truth, to the true components with the Hungarian algorithm (Appendix~\ref{appendix:section:component_matching}). To quantify the speed-up from the state-space representation, we also fitted a \textit{batch-GP} variant of \tted\ that factorizes the full $KTR \times KTR$ covariance matrix instead of using Kalman filtering and smoothing (see the main paper), and compared its wall-clock running time with that of \tted, VBGCP, and \tstd\ at ranks $R \in \{1, 3, 5, 7, 9\}$.

\par\vspace{1ex}\noindent\textbf{Results}\par\vspace{0.5ex} %

\begin{figure}[htbp]
    \centering
    \includegraphics[width=0.32\linewidth]{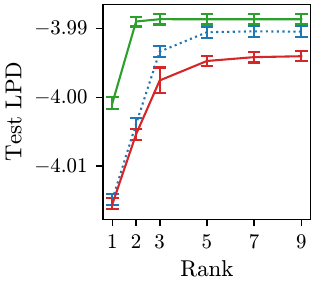}\hfill
    \includegraphics[width=0.32\linewidth]{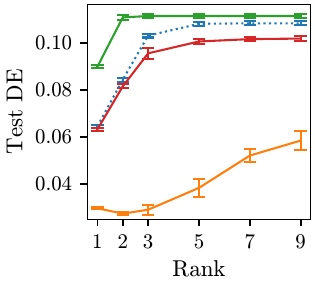}\hfill
    \includegraphics[width=0.32\linewidth]{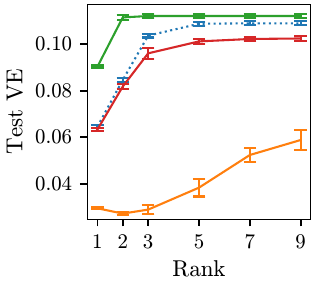}\\[2pt]
    \includegraphics[width=0.32\linewidth]{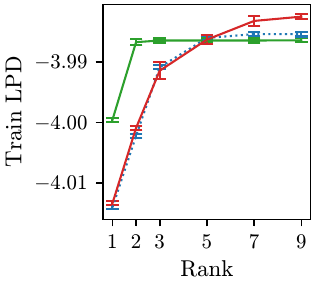}\hfill
    \includegraphics[width=0.32\linewidth]{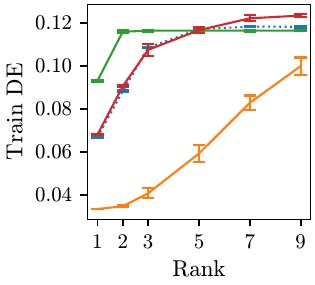}\hfill
    \includegraphics[width=0.32\linewidth]{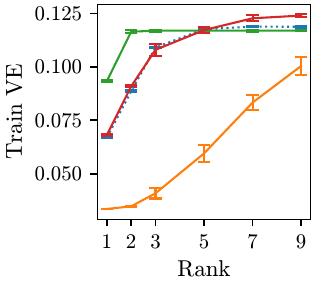}\\[2pt]
    \includegraphics[trim=56 0 57 0,clip]{figures/test_legend.pdf}
    \caption{\textbf{Synthetic Experiment: test and train fit on the warped data.} Test (top) and train (bottom) LPD, DE, and VE (left to right) across ranks. \tstd\ has no likelihood, and thus its LPD is not shown.}
    \label{fig:sub:synthetic:metrics:warped}
\end{figure}

\textbf{Held-out fit} Figure~\ref{fig:sub:synthetic:metrics:warped} shows the test (top) and train (bottom) metrics across ranks. \tted\ reaches its best test LPD, DE, and VE at the true rank $R=2$ and remains there for larger ranks, whereas \texttt{TTeD[no-warp]} and VBGCP improve up to $R \approx 5$ and stay below \tted. For $R \geq 3$, the test scores follow a clear order, \tted\ $>$ \texttt{TTeD[no-warp]} $>$ VBGCP: the gap between \texttt{TTeD[no-warp]} and VBGCP reflects the contribution of the smoothness prior, and that between \tted\ and \texttt{TTeD[no-warp]} the contribution of the warping functions. \tstd\ scores well below the other methods at every rank. For $R \geq 7$, VBGCP slightly surpasses \tted\ on the training entries while remaining below it on the test entries, and thus VBGCP has a larger gap between its training and test fit.

\begin{figure}[htbp]
    \centering
    \begin{subfigure}[t]{0.48\linewidth}
        \centering
        \vspace{0pt}
        \includegraphics[width=\linewidth]{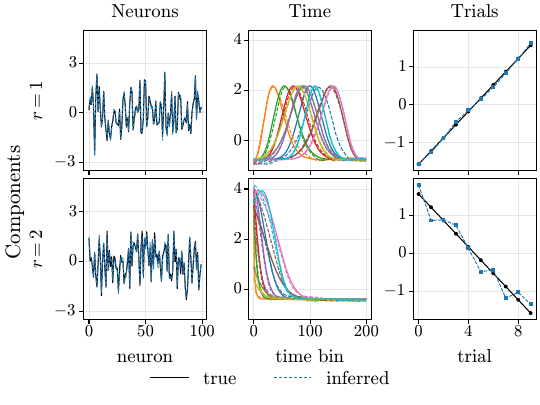}
        \caption{Warped data}\label{fig:sub:synthetic:ard:warped}
    \end{subfigure}
    \hfill
    \begin{subfigure}[t]{0.48\linewidth}
        \centering
        \vspace{0pt}
        \includegraphics[width=\linewidth]{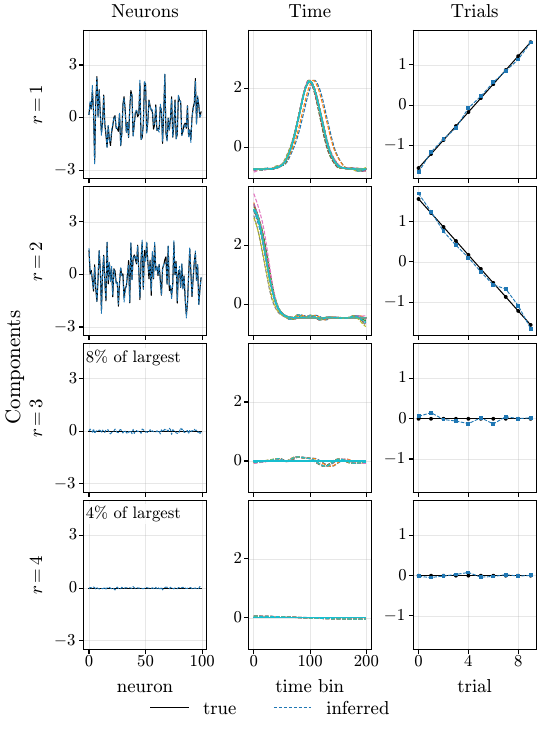}
        \caption{Identity warps}\label{fig:sub:synthetic:ard:identity}
    \end{subfigure}
    \caption{\textbf{Synthetic Experiment: ARD-selected components of \tted}\ on (a) the warped data and (b) the identity-warp control (maximum rank $R=9$; ground truth $R=2$). Each row shows the neuron, time, and trial factors of a retained component (dashed) against the ground truth (solid); components beyond the second are labeled with their magnitude relative to the largest component. \tted\ recovers the two ground-truth components accurately on both data sets. On the identity-warp data, it retains additional but negligible components.}
    \label{fig:appendix:synthetic_results:ard}
\end{figure}

\begin{figure}[htbp]
    \centering
    \begin{subfigure}[t]{0.48\linewidth}
        \centering
        \vspace{0pt}
        \includegraphics[width=\linewidth]{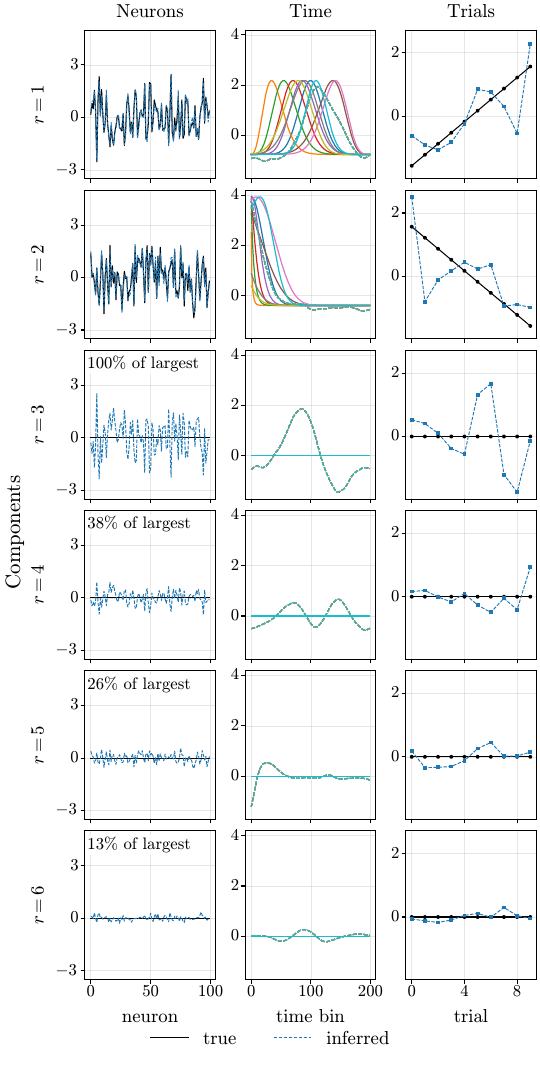}
        \caption{Warped data}\label{fig:sub:synthetic:nowarp:warped}
    \end{subfigure}
    \hfill
    \begin{subfigure}[t]{0.48\linewidth}
        \centering
        \vspace{0pt}
        \includegraphics[width=\linewidth]{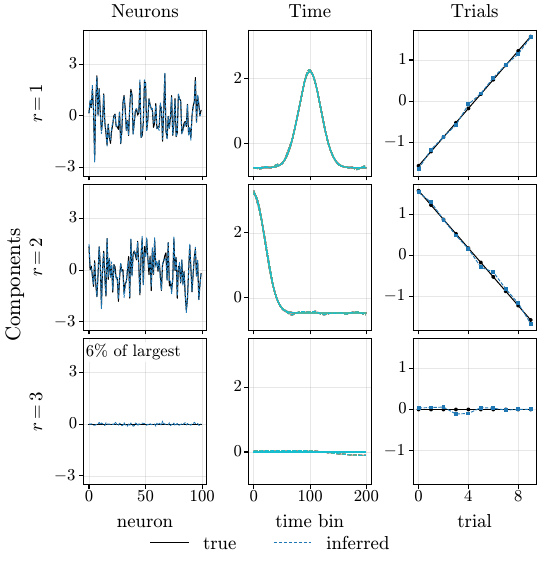}
        \caption{Identity warps}\label{fig:sub:synthetic:nowarp:identity}
    \end{subfigure}
    \caption{\textbf{Synthetic Experiment: ARD-selected components of \texttt{TTeD[no-warp]}} on (a) the warped data and (b) the identity-warp control (maximum rank $R=9$; ground truth $R=2$), as in Figure~\ref{fig:appendix:synthetic_results:ard}. On the warped data, \texttt{TTeD[no-warp]} retains additional components to compensate for unmodeled trial-to-trial timing variability; on the identity-warp data, it recovers the two ground-truth components and retains only small additional ones.}
    \label{fig:appendix:synthetic:ard:nowarp}
\end{figure}

\begin{figure}[htbp]
    \centering
    \begin{subfigure}[t]{0.48\linewidth}
        \centering
        \vspace{0pt}
        \includegraphics[width=\linewidth]{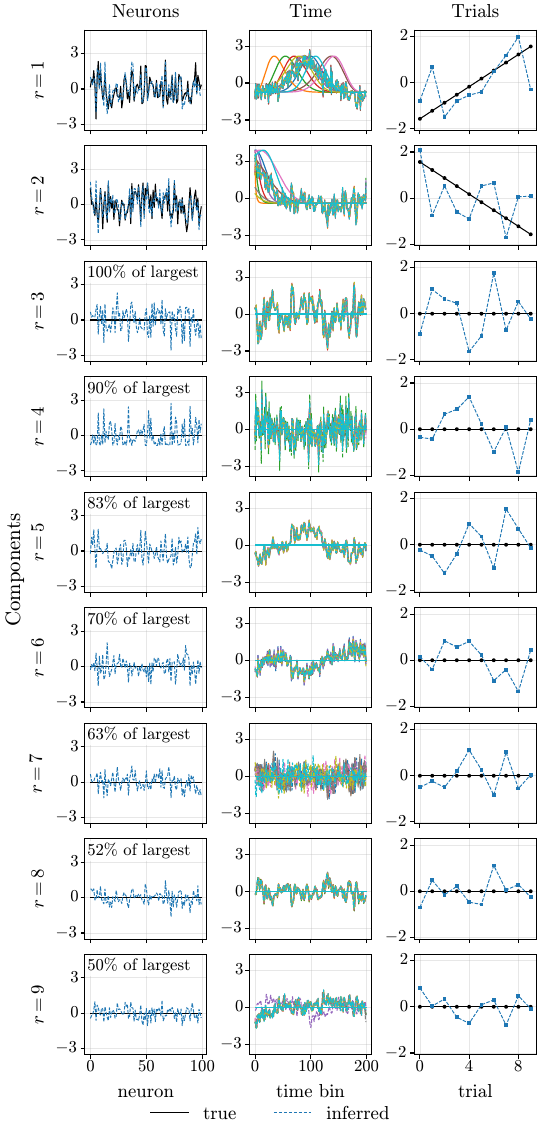}
        \caption{Warped data}\label{fig:sub:synthetic:tstd:warped}
    \end{subfigure}
    \hfill
    \begin{subfigure}[t]{0.48\linewidth}
        \centering
        \vspace{0pt}
        \includegraphics[width=\linewidth]{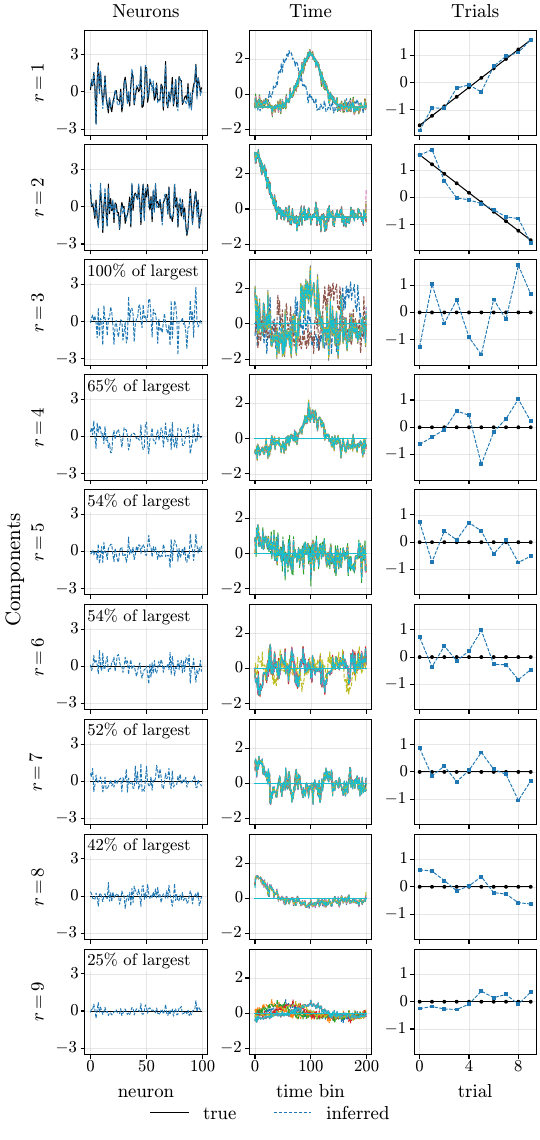}
        \caption{Identity warps}\label{fig:sub:synthetic:tstd:identity}
    \end{subfigure}
    \caption{\textbf{Synthetic Experiment: components of \tstd}\ on (a) the warped data and (b) the identity-warp control (rank $R=9$; ground truth $R=2$), as in Figure~\ref{fig:appendix:synthetic_results:ard}. \tstd\ does not select the rank, and thus all nine components are retained.}
    \label{fig:synthetic:tstd:components}
\end{figure}

\textbf{Components selected by ARD}
Figure~\ref{fig:sub:synthetic:ard:warped} shows the components recovered by \tted, and Figure~\ref{fig:sub:synthetic:nowarp:warped} those recovered by \texttt{TTeD[no-warp]}, both fitted with a maximum rank of $R=9$ to data generated with $R=2$; the retained components are matched to the ground truth as described in Appendix~\ref{appendix:section:component_matching}. \tted\ retains only the two ground-truth components and prunes the remaining seven. \texttt{TTeD[no-warp]} retains six: without a mechanism to align trials, it uses additional components to absorb the trial-to-trial timing noise, offsetting its model misspecification. \tstd, which does not select the rank, uses all nine components, and its trial factors deviate from the ground truth (Figure~\ref{fig:sub:synthetic:tstd:warped}). This highlights a tension between trial factors and timing variability: when misalignment is not modeled explicitly, it is absorbed into the trial factors, inflating the rank and obscuring the interpretation of the components. In addition, \tted\ captures the trial-to-trial variability by learning per-trial temporal factors accurately (Figure~\ref{fig:sub:synthetic:ard:warped}). In contrast, \texttt{TTeD[no-warp]} learns a single temporal profile shared across trials, which blurs the trial-specific timing (Figure~\ref{fig:sub:synthetic:nowarp:warped}), and the temporal factors of \tstd\ are noisy and do not follow the per-trial ground truth (Figure~\ref{fig:sub:synthetic:tstd:warped}).

\begin{figure}[htbp]
    \centering
    \includegraphics[width=0.32\linewidth]{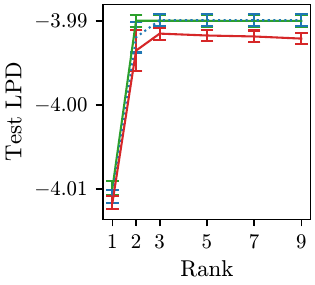}\hfill
    \includegraphics[width=0.32\linewidth]{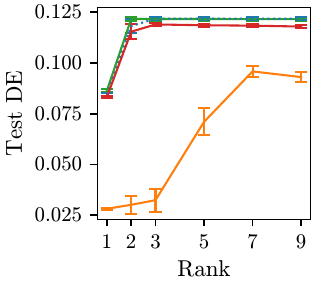}\hfill
    \includegraphics[width=0.32\linewidth]{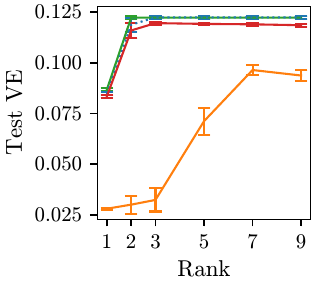}\\[2pt]
    \includegraphics[width=0.32\linewidth]{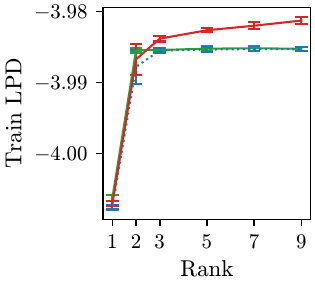}\hfill
    \includegraphics[width=0.32\linewidth]{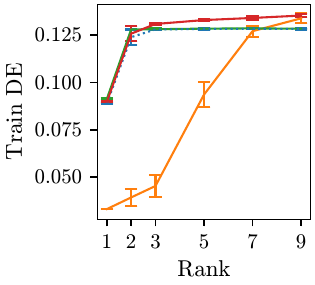}\hfill
    \includegraphics[width=0.32\linewidth]{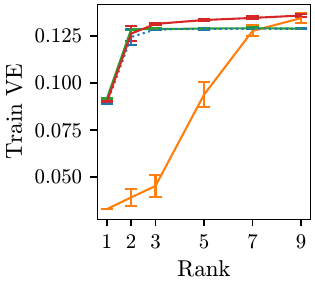}\\[2pt]
    \includegraphics[trim=56 0 57 0,clip]{figures/test_legend.pdf}
    \caption{\textbf{Synthetic Experiment: test and train fit on the identity-warp control.} Test (top) and train (bottom) LPD, DE, and VE (left to right) across ranks. \tstd\ has no likelihood, and thus its LPD is not shown.}
    \label{fig:sub:synthetic:metrics:identity}
\end{figure}

\textbf{Control experiment with identity warps}
A flexible warping model could in principle introduce spurious temporal distortions even when the trials are already aligned. To test this, we fitted \tted\ and \texttt{TTeD[no-warp]} across ranks to the identity-warp data set, which has no trial-to-trial timing variability.
Figures~\ref{fig:sub:synthetic:ard:identity} and~\ref{fig:sub:synthetic:nowarp:identity} show the components recovered from the identity-warp data with a maximum rank of $R=9$. Both \tted\ and \texttt{TTeD[no-warp]} recover the two ground-truth components; the additional components they retain are small (at most 8\% of the magnitude of the largest). Their test and train metrics coincide at every rank (Figure~\ref{fig:sub:synthetic:metrics:identity}), and thus the warping functions cost no accuracy when the trials are already aligned. Hence, \tted\ does not force artificial distortions where there are none. \tstd\ again uses all nine components (Figure~\ref{fig:sub:synthetic:tstd:identity}).

\textbf{Running time} Table~\ref{tab:runtime_synthetic} reports the running times. The state-space representation makes each iteration of \tted\ 10$\times$ to 952$\times$ faster than its batch-GP counterpart from $R = 1$ to $R = 9$, with the gap widening with rank as the batch cost grows cubically in $KTR$; the batch-GP fits did not finish within 5 hours for $R \geq 5$. Learning the warps adds little overhead: \tted\ runs about as fast as \texttt{TTeD[no-warp]} at every rank, and only moderately slower than VBGCP. \tstd\ is the fastest, but also the least accurate (Figure~\ref{fig:sub:synthetic:metrics:warped}).

\begin{table}[H]
\centering
\footnotesize
\setlength{\tabcolsep}{4pt}
\begin{tabular}{lrrrrr}
\toprule
 & $R=1$ & $R=3$ & $R=5$ & $R=7$ & $R=9$ \\
\midrule
\multicolumn{6}{l}{\emph{Total run time}} \\
\tstd\ & 2 s & 6 s & 31 s & 53 s & 1.6 min \\
VBGCP & 59 s & 1.4 min & 1.4 min & 1.4 min & 1.4 min \\
\texttt{TTeD[no-warp]} & 1.2 min & 2.1 min & 2.7 min & 3.3 min & 4.0 min \\
\texttt{TTeD[shift]} & 1.2 min & 2.2 min & 2.7 min & 3.3 min & 4.0 min \\
\texttt{TTeD[kumaraswamy]} & 1.2 min & 2.2 min & 2.7 min & 3.3 min & 4.1 min \\
\textbf{\tted} & \textbf{1.3 min} & \textbf{2.2 min} & \textbf{2.8 min} & \textbf{3.5 min} & \textbf{4.0 min} \\
\tted, batch GP & 12.0 min & 3.4 h & - & - & - \\
\midrule
\multicolumn{6}{l}{\emph{Time per iteration (s)}} \\
\textbf{\tted} & \textbf{0.15} & \textbf{0.25} & \textbf{0.32} & \textbf{0.40} & \textbf{0.45} \\
\tted, batch GP & 1.43 & 27.3 & 82.3 & 219 & 432 \\
\textbf{Speed-up} & \textbf{10}$\times$ & \textbf{107}$\times$ & \textbf{257}$\times$ & \textbf{544}$\times$ & \textbf{952}$\times$ \\
\bottomrule
\end{tabular}
\caption{\textbf{Running time on the warped synthetic data.} The state-space formulation of \tted\ (bold) reduces the time per iteration by 10$\times$ to 952$\times$ relative to its batch-GP counterpart, with the gap growing with rank; the batch-GP fits did not finish within 5 hours for $R \geq 5$ (-).}
\label{tab:runtime_synthetic}
\end{table}

\newpage
\subsection{Rat OFC}
\label{appendix:section:ofc}
\begin{figure}[htbp]
    \centering
    \includegraphics[width=0.32\linewidth]{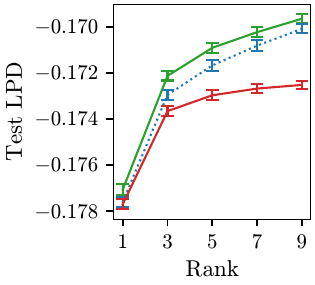}\hfill
    \includegraphics[width=0.32\linewidth]{figures/ofc/e4da327/test_de.pdf}\hfill
    \includegraphics[width=0.32\linewidth]{figures/ofc/e4da327/test_r2.pdf}\\[2pt]
    \includegraphics[width=0.32\linewidth]{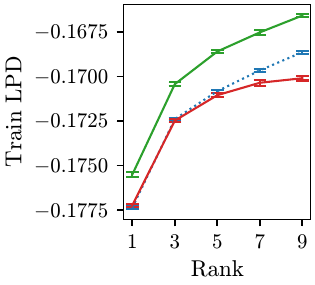}\hfill
    \includegraphics[width=0.32\linewidth]{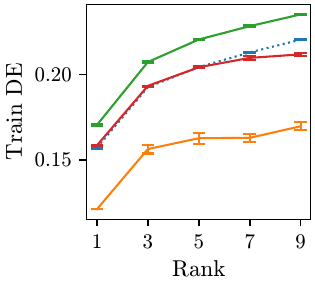}\hfill
    \includegraphics[width=0.32\linewidth]{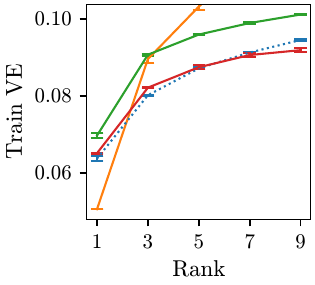}\\[2pt]
    \includegraphics[trim=56 0 57 0,clip]{figures/test_legend.pdf}
    \caption{\textbf{Rat OFC: test and train fit.} Test (top) and train (bottom) LPD, DE, and VE (left to right) across ranks. \tstd\ has no likelihood, and thus its LPD is not shown.}
    \label{fig:appendix:ofc:rank_metrics}
\end{figure}

Figure~\ref{fig:appendix:ofc:rank_metrics} complements the held-out fit on the rat OFC data in the main text with the corresponding training scores.

\newpage
\subsection{Primate Motor Cortex}
\label{appendix:section:primate:population}
\begin{figure}[htbp]
    \centering
    \includegraphics[width=0.6\linewidth]{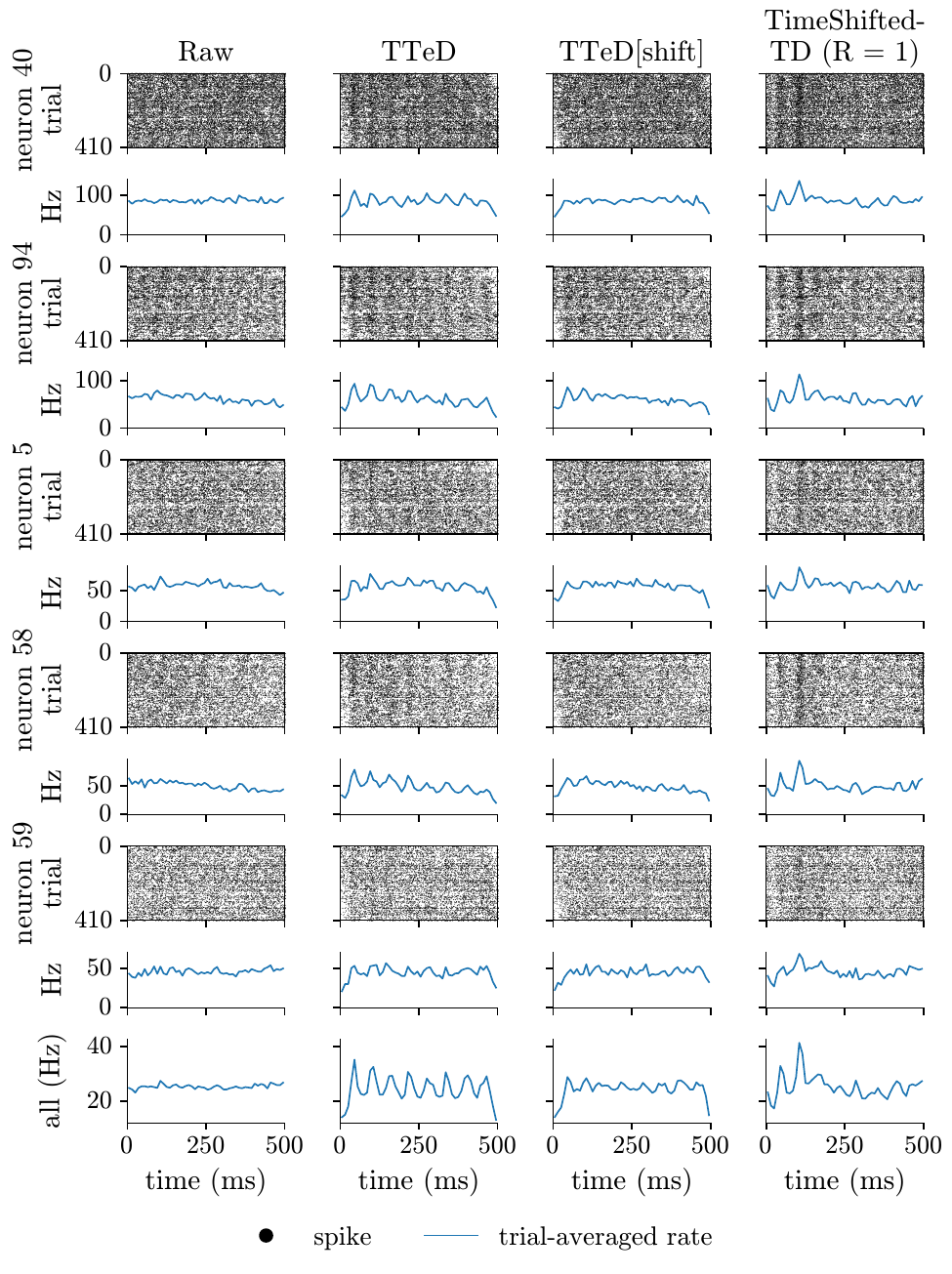}
    \caption{\textbf{Primate motor cortex: alignment.} Spike rasters and trial-averaged firing rates of the five neurons with the highest spike counts, in raw time and in the aligned time of each method (bottom: population rate over all neurons). The trial-averaged rates, nearly flat in raw time, show sharp oscillations after alignment with \tted; \texttt{TTeD[shift]} recovers weaker oscillations at similar times, and \tstd\ ($R = 1$) recovers only the first two peaks.}
    \label{fig:primate:alignment}
\end{figure}

\begin{figure}[htbp]
    \centering
    \includegraphics[width=0.32\linewidth]{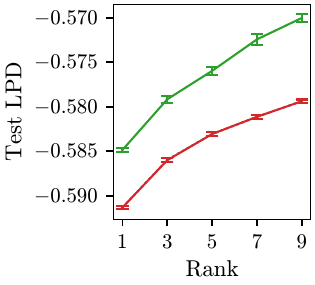}\hfill
    \includegraphics[width=0.32\linewidth]{figures/primate_motor_cortex/e4da327/test_de.pdf}\hfill
    \includegraphics[width=0.32\linewidth]{figures/primate_motor_cortex/e4da327/test_r2.pdf}\\[2pt]
    \includegraphics[width=0.32\linewidth]{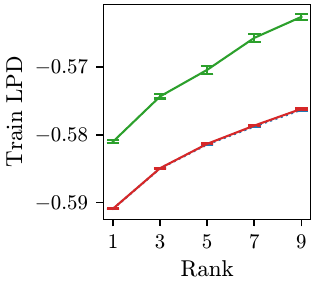}\hfill
    \includegraphics[width=0.32\linewidth]{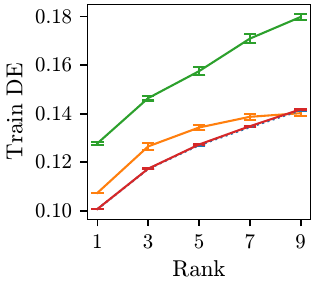}\hfill
    \includegraphics[width=0.32\linewidth]{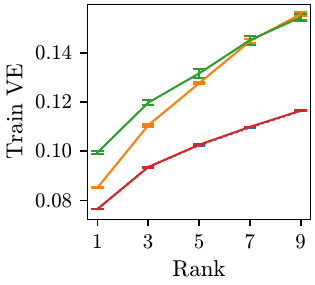}\\[2pt]
    \includegraphics[trim=56 0 57 0,clip]{figures/test_legend.pdf}
    \caption{\textbf{Primate motor cortex: test and train fit.} Test (top) and train (bottom) LPD, DE, and VE (left to right) across ranks. \tstd\ has no likelihood, and thus its LPD is not shown.}
    \label{fig:appendix:primate:rank_metrics}
\end{figure}

\begin{figure}[htbp]
    \centering
    \includegraphics[width=0.65\linewidth]{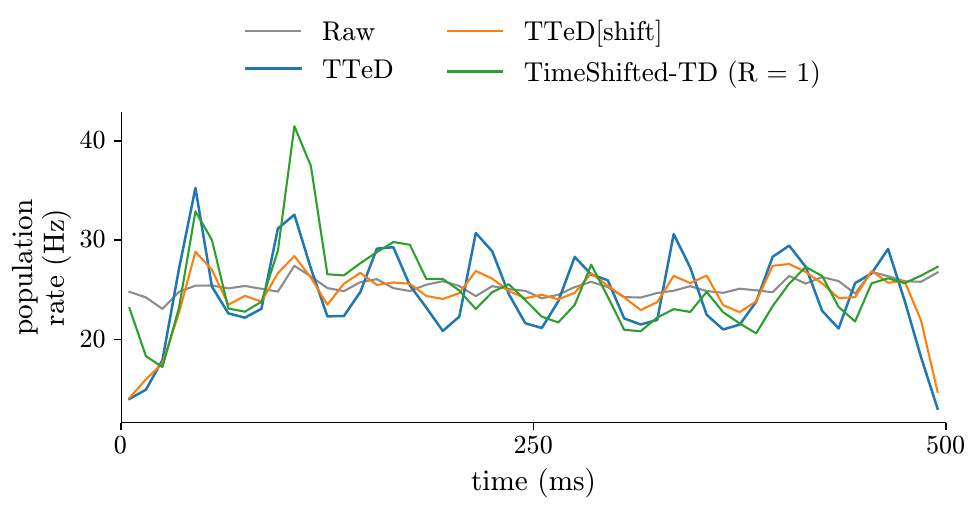}
    \caption{\textbf{Primate motor cortex: population rate.} Trial-averaged population firing rate in raw time and in the aligned time of each method (overlaid version of the bottom row of Figure~\ref{fig:primate:alignment}).}
    \label{fig:primate:population}
\end{figure}

Figures~\ref{fig:primate:alignment}, \ref{fig:primate:population}, and~\ref{fig:appendix:primate:rank_metrics} complement the primate motor cortex results in the main text with the inferred alignment, the trial-averaged population rate, and the test LPD and training scores.

\textbf{Alignment} Figure~\ref{fig:primate:alignment} shows spike rasters and trial-averaged firing rates of five neurons. In raw time, the trial-averaged rates are nearly flat across the 500\,ms window. After alignment with \tted, they show sharp oscillations, most prominently in the first two peaks, that are averaged out by the trial-to-trial timing variability in the raw data. This is consistent with \citet{williams2020discovering}, who showed a similar oscillation pattern during movement preparation. In comparison, \texttt{TTeD[shift]} recovers weaker oscillations at similar times, and, unlike \tted, \tstd\ ($R = 1$) recovers only the first two peaks, the second one larger, and not the later oscillations. This result suggests that the non-linear warping functions of \tted\ help recover sharper and more consistent oscillations throughout the window.

\FloatBarrier

\subsection{Rat Motor Cortex}
\label{section:experiments:ratmc}

\textbf{Data} Multi-day recordings from rat motor cortex during a timed lever pressing task \citep{dhawale2017automated}: $N = 30$ neurons, $K = 1266$ trials, binned into $T = 200$ time bins, with a trial window from 500\,ms before to 1500\,ms after the first lever press. Inter-press intervals varied 0.5--1\,s, requiring precise alignment to uncover the underlying activity. We use a bin width of 10\,ms in our analysis.

\begin{figure}[htbp]
    \centering
    \includegraphics[width=0.75\linewidth]{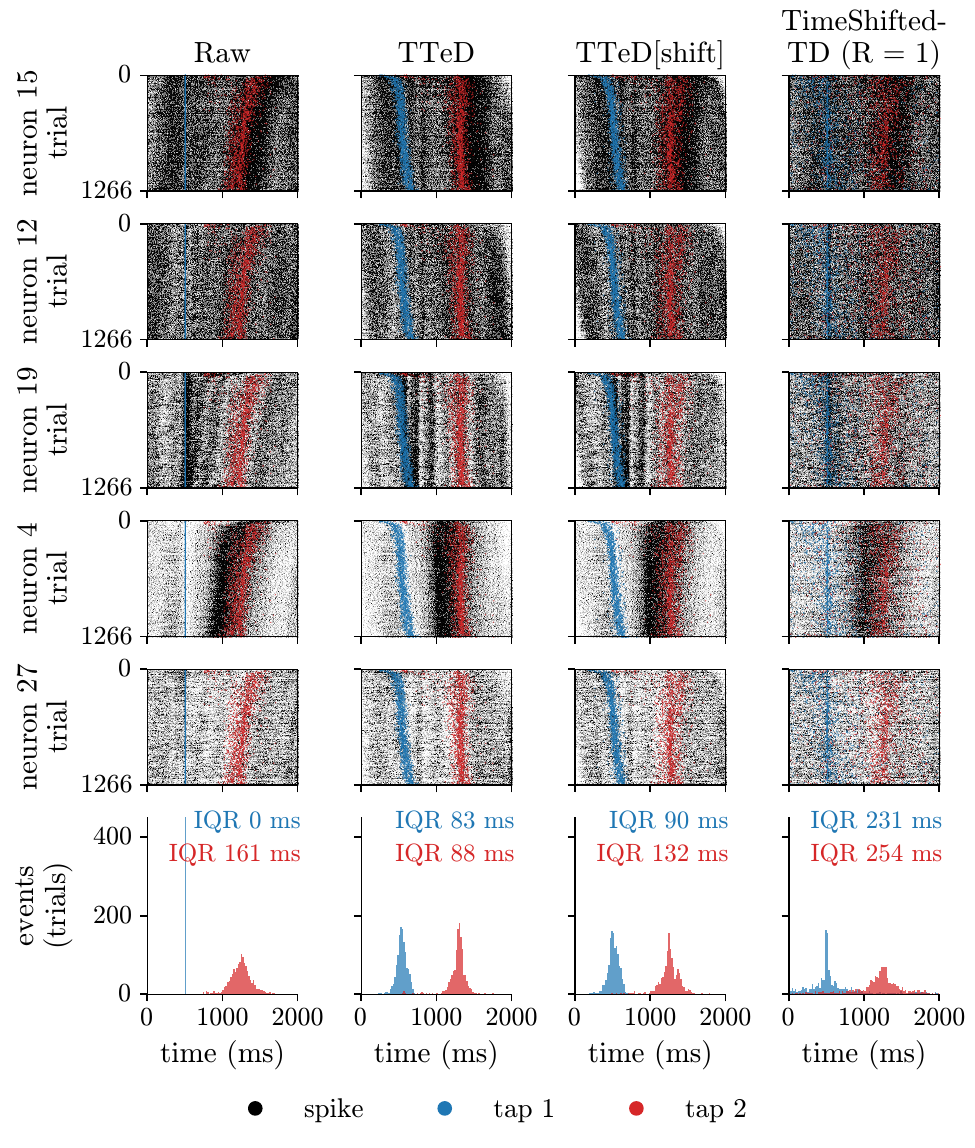}
    \caption{\textbf{Rat motor cortex: alignment.} Spike rasters of five neurons (rows) across the $K=1266$ trials, in raw time and in the aligned time of \tted\ and \texttt{TTeD[shift]} ($R=9$) and \tstd\ ($R=1$) (columns), with the first (blue) and second (red) lever press of each trial. The bottom row shows the distribution of the press times across trials and their IQR. \tted\ reduces the IQR of the second press from 161 to 88\,ms, while that of the first press, zero in raw time, rises to 83\,ms; after alignment, a rippling pattern emerges in the spiking around the first press (e.g., neuron 19).}
    \label{fig:ratmc:alignment}
\end{figure}

\textbf{Alignment} Figure~\ref{fig:ratmc:alignment} shows spike rasters of five neurons, with the times of the first and second lever presses overlaid on each trial. The press times are not used for fitting. Since the trials are aligned to the first press, its spread across trials is zero in raw time, whereas the second press, which follows after a variable interval, has an interquartile range (IQR) of 161\,ms. \tted\ aligns the two presses jointly: it reduces the IQR of the second press to 88\,ms, at the cost of spreading the first press to 83\,ms. While this may appear to be a misalignment of the first press, a clear rippling pattern emerges in the spiking around the first press after alignment (most visibly for neuron 19), which is not visible in raw time. This suggests that \tted\ aligns the neural activity around the press rather than the recorded press time itself. \texttt{TTeD[shift]} shows a similar but less concentrated alignment, with a wider spread of both presses (132\,ms for the second and 90\,ms for the first), since a single shift per trial cannot align two events whose interval varies across trials, and \tstd\ ($R=1$) spreads both presses (231 and 254\,ms).

\begin{figure}[htbp]
    \centering
    \includegraphics[width=0.32\linewidth]{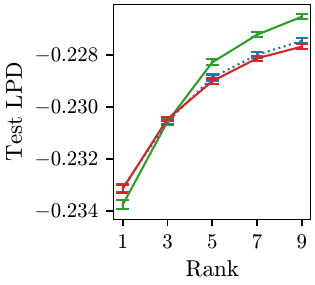}\hfill
    \includegraphics[width=0.32\linewidth]{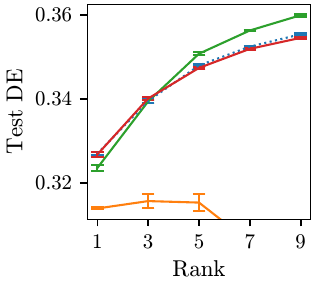}\hfill
    \includegraphics[width=0.32\linewidth]{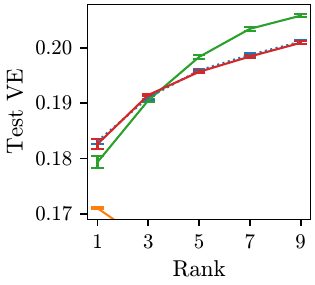}\\[2pt]
    \includegraphics[width=0.32\linewidth]{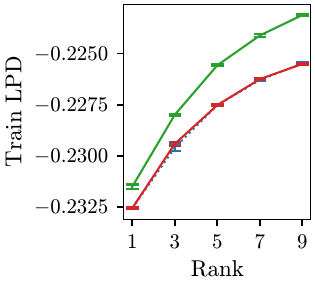}\hfill
    \includegraphics[width=0.32\linewidth]{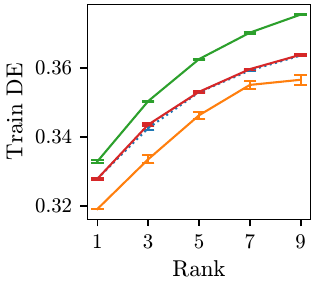}\hfill
    \includegraphics[width=0.32\linewidth]{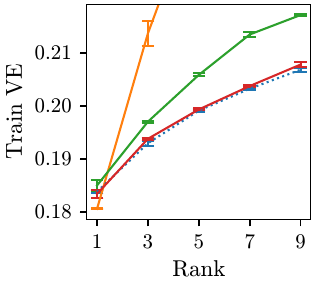}\\[2pt]
    \includegraphics[trim=56 0 57 0,clip]{figures/test_legend.pdf}
    \caption{\textbf{Rat motor cortex: test and train fit.} Test (top) and train (bottom) LPD, DE, and VE (left to right) across ranks. \tstd\ has no likelihood, and thus its LPD is not shown.}
    \label{fig:main:de:ratmc}
\end{figure}

\textbf{Held-out fit} Figure~\ref{fig:main:de:ratmc} shows test LPD, DE, and VE on the rat motor cortex data set. VBGCP has a higher score at $R=1$, the two methods are comparable at $R=3$, and \tted\ is slightly higher for $R \geq 5$; \texttt{TTeD[no-warp]} overlaps VBGCP. The warping baseline \tstd\ is below both at every rank.

\FloatBarrier

\subsection{Mouse Olfaction}
\label{section:experiments:olfaction}

\textbf{Data} Recordings from the olfactory bulb of mice during repeated presentations of the odor pinene \citep{wilson2017primacy}: $N = 30$ neurons and $K = 45$ trials, binned into $T = 130$ time bins spanning a 500\,ms window aligned to odor onset (bin width of $500/130 \approx 3.85$\,ms). The odor response is locked to the animal's sniff (inhalation), whose onset varies across trials, causing temporal misalignment.

\begin{figure}[htbp]
    \centering
    \includegraphics[width=0.8\linewidth]{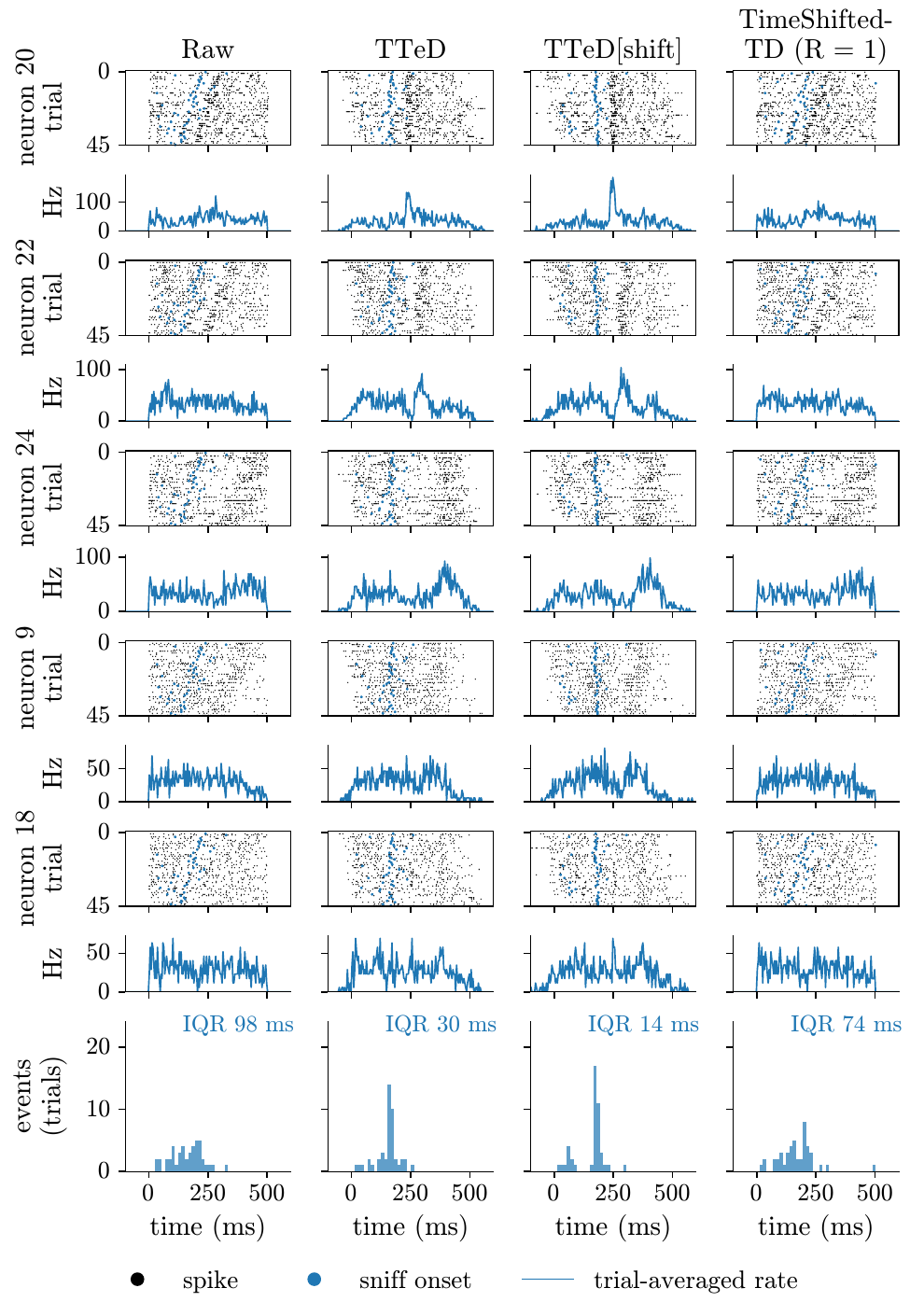}
    \caption{\textbf{Mouse olfaction: alignment.} Spike rasters of five neurons (rows) across the $K=45$ trials, in raw time and in the aligned time inferred by \tted, \texttt{TTeD[shift]}, and \tstd\ (columns). Blue markers show the sniff onset of each trial; the bottom row shows their distribution across trials and their IQR.}
    \label{fig:olfaction:alignment}
\end{figure}

\textbf{Alignment} Figure~\ref{fig:olfaction:alignment} shows spike rasters of five neurons with the sniff onset of each trial overlaid. The sniff onsets are not used for fitting. Alignment with \tted\ reduces the IQR of the sniff onsets across trials from 98 to 30\,ms, and the responses that follow the sniff line up accordingly. \texttt{TTeD[shift]} achieves a tighter concentration (14\,ms). Both \tted\ and \texttt{TTeD[shift]} recover response peaks that follow the sniff onset in each trial, whereas \tstd\ ($R=1$) reduces the IQR only to 74\,ms, and its aligned trial-averaged activity is very similar to that of the raw spikes.

\begin{figure}[htbp]
    \centering
    \includegraphics[width=0.32\linewidth]{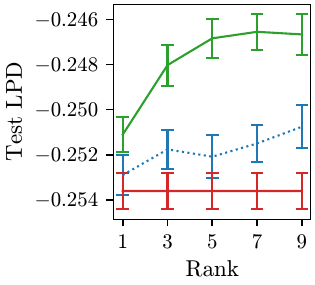}\hfill
    \includegraphics[width=0.32\linewidth]{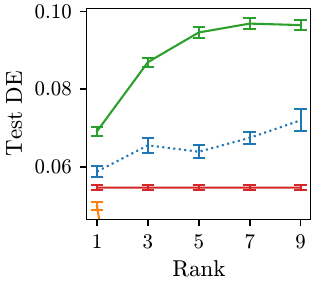}\hfill
    \includegraphics[width=0.32\linewidth]{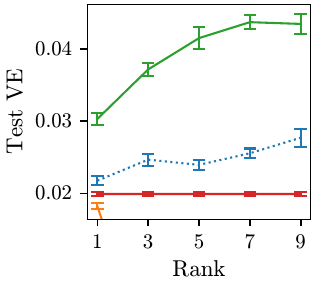}\\[2pt]
    \includegraphics[width=0.32\linewidth]{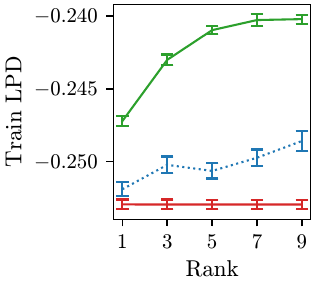}\hfill
    \includegraphics[width=0.32\linewidth]{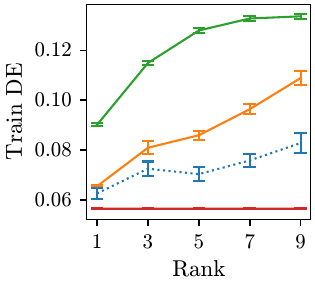}\hfill
    \includegraphics[width=0.32\linewidth]{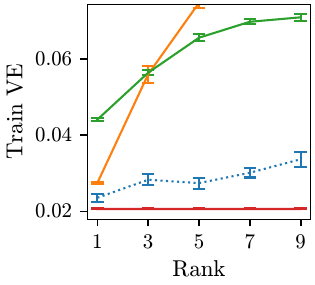}\\[2pt]
    \includegraphics[trim=56 0 57 0,clip]{figures/test_legend.pdf}
    \caption{\textbf{Mouse olfaction: test and train fit.} Test (top) and train (bottom) LPD, DE, and VE (left to right) across ranks. \tstd\ has no likelihood, and thus its LPD is not shown.}
    \label{fig:main:de:olfaction}
\end{figure}

\textbf{Held-out fit} In Figure~\ref{fig:main:de:olfaction}, \tted\ attains the highest test LPD, DE, and VE at every rank, followed by \texttt{TTeD[no-warp]} and VBGCP, whose scores do not change with rank. \texttt{TTeD[no-warp]} is above VBGCP at every rank, which shows the benefit of the smoothness prior on the temporal factors even without alignment.

\FloatBarrier

\subsection{Ablation Experiments}
\label{appendix:subsec:ablation_studies}

To isolate the contribution of each component of our warping function \eqref{eq: warping_function}, we test \tted\ against three restricted variants, each ablating part of the warping function: \texttt{TTeD[no-warp]}, which fixes the warp to the identity; \texttt{TTeD[shift]}, which allows only a per-trial additive shift; and \texttt{TTeD[kumaraswamy]}, which allows the non-linear Kumaraswamy-CDF distortion but no shift. Table~\ref{table:ablation:baselines} summarizes these variants alongside the full \tted\ model and their fixed versus learned warping parameters.

\begin{table}[H]
    \centering
    \begin{tabular}{llccc}
        \toprule
        \textbf{Method} & \textbf{Function class} & $a_k$ & $b_k$ & $c_k$ \\
        \midrule
        \texttt{TTeD[no-warp]}                      & identity                      & $1$ (fixed) & $1$ (fixed) & $0$ (fixed) \\
        \texttt{TTeD[shift]}                        & shift-only                    & $1$ (fixed) & $1$ (fixed) & learned \\
        \texttt{TTeD[kumaraswamy]}                  & non-linear, no shift          & learned & learned & $0$ (fixed) \\
        \tted\ (full model)                         & non-linear + shift            & learned & learned & learned \\
        \bottomrule
    \end{tabular}
    \caption{\tted\ with ablation models as its special cases, $\omega(k,t) = \text{Kumaraswamy-CDF}(t/(T_k-1); a_k, b_k) + c_k$ \eqref{eq: warping_function}, parameterized by the Kumaraswamy shape parameters $a_k, b_k$ and additive shift $c_k$.}
    \label{table:ablation:baselines}
\end{table}

\begin{table}[H]
\centering
\footnotesize
\setlength{\tabcolsep}{3pt}
\begin{tabular}{lrrrrr}
\toprule
 & $R=1$ & $R=3$ & $R=5$ & $R=7$ & $R=9$ \\
\midrule
\multicolumn{6}{l}{\textbf{Warped data}} \\
\midrule
\multicolumn{6}{l}{\emph{Test log predictive density}} \\
\tted\texttt{[no-warp]} & $-4.0148{\scriptstyle\,\pm .0008}$ & $-3.9934{\scriptstyle\,\pm .0008}$ & $-3.9905{\scriptstyle\,\pm .0008}$ & $-3.9904{\scriptstyle\,\pm .0008}$ & $-3.9905{\scriptstyle\,\pm .0008}$ \\
\tted\texttt{[shift]} & $-4.0015{\scriptstyle\,\pm .0009}$ & $-3.9893{\scriptstyle\,\pm .0008}$ & $-3.9893{\scriptstyle\,\pm .0008}$ & $-3.9893{\scriptstyle\,\pm .0008}$ & $-3.9893{\scriptstyle\,\pm .0008}$ \\
\tted\texttt{[kumaraswamy]} & $-4.0009{\scriptstyle\,\pm .0009}$ & $\mathbf{-3.9887}{\scriptstyle\,\pm .0008}$ & $\mathbf{-3.9887}{\scriptstyle\,\pm .0008}$ & $\mathbf{-3.9887}{\scriptstyle\,\pm .0008}$ & $\mathbf{-3.9887}{\scriptstyle\,\pm .0008}$ \\
\tted & $\mathbf{-4.0008}{\scriptstyle\,\pm .0009}$ & $\mathbf{-3.9887}{\scriptstyle\,\pm .0008}$ & $\mathbf{-3.9887}{\scriptstyle\,\pm .0008}$ & $\mathbf{-3.9887}{\scriptstyle\,\pm .0008}$ & $\mathbf{-3.9887}{\scriptstyle\,\pm .0008}$ \\
\midrule
\multicolumn{6}{l}{\emph{Test deviance explained}} \\
\tted\texttt{[no-warp]} & $0.0644{\scriptstyle\,\pm .0006}$ & $0.1033{\scriptstyle\,\pm .0008}$ & $0.1083{\scriptstyle\,\pm .0008}$ & $0.1085{\scriptstyle\,\pm .0008}$ & $0.1085{\scriptstyle\,\pm .0009}$ \\
\tted\texttt{[shift]} & $0.0886{\scriptstyle\,\pm .0005}$ & $0.1105{\scriptstyle\,\pm .0009}$ & $0.1104{\scriptstyle\,\pm .0009}$ & $0.1105{\scriptstyle\,\pm .0009}$ & $0.1104{\scriptstyle\,\pm .0009}$ \\
\tted\texttt{[kumaraswamy]} & $0.0898{\scriptstyle\,\pm .0006}$ & $0.1116{\scriptstyle\,\pm .0009}$ & $\mathbf{0.1116}{\scriptstyle\,\pm .0009}$ & $\mathbf{0.1116}{\scriptstyle\,\pm .0009}$ & $\mathbf{0.1116}{\scriptstyle\,\pm .0009}$ \\
\tted & $\mathbf{0.0899}{\scriptstyle\,\pm .0006}$ & $\mathbf{0.1117}{\scriptstyle\,\pm .0009}$ & $\mathbf{0.1116}{\scriptstyle\,\pm .0009}$ & $\mathbf{0.1116}{\scriptstyle\,\pm .0009}$ & $\mathbf{0.1116}{\scriptstyle\,\pm .0009}$ \\
\midrule
\multicolumn{6}{l}{\emph{Test variance explained}} \\
\tted\texttt{[no-warp]} & $0.0645{\scriptstyle\,\pm .0006}$ & $0.1037{\scriptstyle\,\pm .0008}$ & $0.1088{\scriptstyle\,\pm .0008}$ & $0.1090{\scriptstyle\,\pm .0008}$ & $0.1090{\scriptstyle\,\pm .0009}$ \\
\tted\texttt{[shift]} & $0.0890{\scriptstyle\,\pm .0005}$ & $0.1110{\scriptstyle\,\pm .0009}$ & $0.1110{\scriptstyle\,\pm .0009}$ & $0.1110{\scriptstyle\,\pm .0009}$ & $0.1110{\scriptstyle\,\pm .0009}$ \\
\tted\texttt{[kumaraswamy]} & $0.0902{\scriptstyle\,\pm .0006}$ & $0.1121{\scriptstyle\,\pm .0009}$ & $0.1121{\scriptstyle\,\pm .0009}$ & $0.1121{\scriptstyle\,\pm .0009}$ & $0.1121{\scriptstyle\,\pm .0009}$ \\
\tted & $\mathbf{0.0903}{\scriptstyle\,\pm .0006}$ & $\mathbf{0.1122}{\scriptstyle\,\pm .0009}$ & $\mathbf{0.1122}{\scriptstyle\,\pm .0009}$ & $\mathbf{0.1122}{\scriptstyle\,\pm .0009}$ & $\mathbf{0.1122}{\scriptstyle\,\pm .0009}$ \\
\midrule\midrule
\multicolumn{6}{l}{\textbf{Identity warps (control)}} \\
\midrule
\multicolumn{6}{l}{\emph{Test log predictive density}} \\
\tted\texttt{[no-warp]} & $-4.0109{\scriptstyle\,\pm .0008}$ & $\mathbf{-3.9899}{\scriptstyle\,\pm .0007}$ & $\mathbf{-3.9899}{\scriptstyle\,\pm .0007}$ & $\mathbf{-3.9899}{\scriptstyle\,\pm .0007}$ & $\mathbf{-3.9900}{\scriptstyle\,\pm .0007}$ \\
\tted\texttt{[shift]} & $-4.0108{\scriptstyle\,\pm .0008}$ & $\mathbf{-3.9899}{\scriptstyle\,\pm .0007}$ & $-3.9900{\scriptstyle\,\pm .0007}$ & $-3.9900{\scriptstyle\,\pm .0007}$ & $\mathbf{-3.9900}{\scriptstyle\,\pm .0007}$ \\
\tted\texttt{[kumaraswamy]} & $-4.0110{\scriptstyle\,\pm .0008}$ & $-3.9900{\scriptstyle\,\pm .0007}$ & $-3.9900{\scriptstyle\,\pm .0007}$ & $-3.9900{\scriptstyle\,\pm .0007}$ & $\mathbf{-3.9900}{\scriptstyle\,\pm .0007}$ \\
\tted & $\mathbf{-4.0099}{\scriptstyle\,\pm .0008}$ & $-3.9900{\scriptstyle\,\pm .0007}$ & $-3.9900{\scriptstyle\,\pm .0007}$ & $-3.9900{\scriptstyle\,\pm .0007}$ & $\mathbf{-3.9900}{\scriptstyle\,\pm .0007}$ \\
\midrule
\multicolumn{6}{l}{\emph{Test deviance explained}} \\
\tted\texttt{[no-warp]} & $0.0846{\scriptstyle\,\pm .0007}$ & $\mathbf{0.1218}{\scriptstyle\,\pm .0007}$ & $\mathbf{0.1218}{\scriptstyle\,\pm .0007}$ & $\mathbf{0.1218}{\scriptstyle\,\pm .0007}$ & $\mathbf{0.1218}{\scriptstyle\,\pm .0007}$ \\
\tted\texttt{[shift]} & $0.0848{\scriptstyle\,\pm .0008}$ & $\mathbf{0.1218}{\scriptstyle\,\pm .0007}$ & $\mathbf{0.1218}{\scriptstyle\,\pm .0007}$ & $\mathbf{0.1218}{\scriptstyle\,\pm .0007}$ & $\mathbf{0.1218}{\scriptstyle\,\pm .0007}$ \\
\tted\texttt{[kumaraswamy]} & $0.0844{\scriptstyle\,\pm .0007}$ & $0.1217{\scriptstyle\,\pm .0008}$ & $0.1217{\scriptstyle\,\pm .0007}$ & $0.1217{\scriptstyle\,\pm .0007}$ & $0.1217{\scriptstyle\,\pm .0008}$ \\
\tted & $\mathbf{0.0864}{\scriptstyle\,\pm .0007}$ & $0.1217{\scriptstyle\,\pm .0008}$ & $0.1217{\scriptstyle\,\pm .0007}$ & $0.1216{\scriptstyle\,\pm .0007}$ & $0.1216{\scriptstyle\,\pm .0008}$ \\
\midrule
\multicolumn{6}{l}{\emph{Test variance explained}} \\
\tted\texttt{[no-warp]} & $0.0848{\scriptstyle\,\pm .0007}$ & $\mathbf{0.1225}{\scriptstyle\,\pm .0007}$ & $\mathbf{0.1225}{\scriptstyle\,\pm .0007}$ & $\mathbf{0.1225}{\scriptstyle\,\pm .0007}$ & $\mathbf{0.1225}{\scriptstyle\,\pm .0007}$ \\
\tted\texttt{[shift]} & $0.0851{\scriptstyle\,\pm .0007}$ & $0.1224{\scriptstyle\,\pm .0007}$ & $0.1224{\scriptstyle\,\pm .0007}$ & $0.1224{\scriptstyle\,\pm .0007}$ & $0.1224{\scriptstyle\,\pm .0007}$ \\
\tted\texttt{[kumaraswamy]} & $0.0847{\scriptstyle\,\pm .0007}$ & $0.1224{\scriptstyle\,\pm .0008}$ & $0.1224{\scriptstyle\,\pm .0007}$ & $0.1224{\scriptstyle\,\pm .0007}$ & $0.1224{\scriptstyle\,\pm .0007}$ \\
\tted & $\mathbf{0.0869}{\scriptstyle\,\pm .0007}$ & $0.1223{\scriptstyle\,\pm .0008}$ & $0.1223{\scriptstyle\,\pm .0007}$ & $0.1223{\scriptstyle\,\pm .0007}$ & $0.1223{\scriptstyle\,\pm .0007}$ \\
\bottomrule
\end{tabular}
\caption{Warp ablation on the two synthetic data sets, with trial-specific warps (top) and identity warps (bottom): held-out performance by rank (mean $\pm$ SEM over 10 seeds; higher is better). Best per rank in bold.}
\label{tab:ablation_synthetic_2_component_test}
\label{tab:ablation_synthetic_2_component_identity_test}
\end{table}

\begin{table}[H]
\centering
\footnotesize
\setlength{\tabcolsep}{3pt}
\begin{tabular}{lrrrrr}
\toprule
 & $R=1$ & $R=3$ & $R=5$ & $R=7$ & $R=9$ \\
\midrule
\multicolumn{6}{l}{\emph{Test log predictive density}} \\
\tted\texttt{[no-warp]} & $-0.2529{\scriptstyle\,\pm .0009}$ & $-0.2518{\scriptstyle\,\pm .0009}$ & $-0.2521{\scriptstyle\,\pm .0009}$ & $-0.2515{\scriptstyle\,\pm .0008}$ & $-0.2508{\scriptstyle\,\pm .0009}$ \\
\tted\texttt{[shift]} & $\mathbf{-0.2506}{\scriptstyle\,\pm .0008}$ & $\mathbf{-0.2479}{\scriptstyle\,\pm .0009}$ & $-0.2470{\scriptstyle\,\pm .0009}$ & $-0.2468{\scriptstyle\,\pm .0008}$ & $\mathbf{-0.2467}{\scriptstyle\,\pm .0008}$ \\
\tted\texttt{[kumaraswamy]} & $-0.2511{\scriptstyle\,\pm .0008}$ & $-0.2480{\scriptstyle\,\pm .0009}$ & $\mathbf{-0.2468}{\scriptstyle\,\pm .0009}$ & $\mathbf{-0.2465}{\scriptstyle\,\pm .0009}$ & $\mathbf{-0.2467}{\scriptstyle\,\pm .0008}$ \\
\tted & $-0.2511{\scriptstyle\,\pm .0008}$ & $-0.2480{\scriptstyle\,\pm .0009}$ & $\mathbf{-0.2468}{\scriptstyle\,\pm .0009}$ & $\mathbf{-0.2465}{\scriptstyle\,\pm .0008}$ & $\mathbf{-0.2467}{\scriptstyle\,\pm .0009}$ \\
\midrule
\multicolumn{6}{l}{\emph{Test deviance explained}} \\
\tted\texttt{[no-warp]} & $0.0588{\scriptstyle\,\pm .0014}$ & $0.0656{\scriptstyle\,\pm .0020}$ & $0.0639{\scriptstyle\,\pm .0017}$ & $0.0675{\scriptstyle\,\pm .0015}$ & $0.0720{\scriptstyle\,\pm .0029}$ \\
\tted\texttt{[shift]} & $\mathbf{0.0720}{\scriptstyle\,\pm .0009}$ & $\mathbf{0.0880}{\scriptstyle\,\pm .0011}$ & $0.0940{\scriptstyle\,\pm .0014}$ & $0.0956{\scriptstyle\,\pm .0014}$ & $0.0962{\scriptstyle\,\pm .0013}$ \\
\tted\texttt{[kumaraswamy]} & $0.0694{\scriptstyle\,\pm .0007}$ & $0.0874{\scriptstyle\,\pm .0012}$ & $\mathbf{0.0951}{\scriptstyle\,\pm .0012}$ & $\mathbf{0.0970}{\scriptstyle\,\pm .0013}$ & $0.0964{\scriptstyle\,\pm .0013}$ \\
\tted & $0.0692{\scriptstyle\,\pm .0012}$ & $0.0870{\scriptstyle\,\pm .0012}$ & $0.0946{\scriptstyle\,\pm .0015}$ & $0.0969{\scriptstyle\,\pm .0014}$ & $\mathbf{0.0965}{\scriptstyle\,\pm .0013}$ \\
\midrule
\multicolumn{6}{l}{\emph{Test variance explained}} \\
\tted\texttt{[no-warp]} & $0.0218{\scriptstyle\,\pm .0006}$ & $0.0247{\scriptstyle\,\pm .0008}$ & $0.0240{\scriptstyle\,\pm .0007}$ & $0.0255{\scriptstyle\,\pm .0007}$ & $0.0277{\scriptstyle\,\pm .0013}$ \\
\tted\texttt{[shift]} & $\mathbf{0.0311}{\scriptstyle\,\pm .0005}$ & $0.0374{\scriptstyle\,\pm .0008}$ & $\mathbf{0.0416}{\scriptstyle\,\pm .0009}$ & $0.0430{\scriptstyle\,\pm .0009}$ & $0.0430{\scriptstyle\,\pm .0010}$ \\
\tted\texttt{[kumaraswamy]} & $0.0296{\scriptstyle\,\pm .0006}$ & $\mathbf{0.0378}{\scriptstyle\,\pm .0007}$ & $0.0415{\scriptstyle\,\pm .0017}$ & $\mathbf{0.0441}{\scriptstyle\,\pm .0011}$ & $\mathbf{0.0434}{\scriptstyle\,\pm .0010}$ \\
\tted & $0.0303{\scriptstyle\,\pm .0008}$ & $0.0371{\scriptstyle\,\pm .0009}$ & $0.0415{\scriptstyle\,\pm .0015}$ & $0.0437{\scriptstyle\,\pm .0010}$ & $\mathbf{0.0434}{\scriptstyle\,\pm .0014}$ \\
\bottomrule
\end{tabular}
\caption{Warp ablation on the olfaction data: held-out performance by rank (mean $\pm$ SEM over 10 seeds; higher is better). Best per rank in bold.}
\label{tab:ablation_olfaction_nbins130_test}
\end{table}

\begin{table}[H]
\centering
\footnotesize
\setlength{\tabcolsep}{3pt}
\begin{tabular}{lrrrrr}
\toprule
 & $R=1$ & $R=3$ & $R=5$ & $R=7$ & $R=9$ \\
\midrule
\multicolumn{6}{l}{\emph{Test log predictive density}} \\
\tted\texttt{[no-warp]} & $-0.5913{\scriptstyle\,\pm .0002}$ & $-0.5860{\scriptstyle\,\pm .0002}$ & $-0.5831{\scriptstyle\,\pm .0002}$ & $-0.5811{\scriptstyle\,\pm .0002}$ & $-0.5794{\scriptstyle\,\pm .0002}$ \\
\tted\texttt{[shift]} & $-0.5871{\scriptstyle\,\pm .0002}$ & $-0.5817{\scriptstyle\,\pm .0003}$ & $-0.5788{\scriptstyle\,\pm .0004}$ & $-0.5760{\scriptstyle\,\pm .0004}$ & $-0.5738{\scriptstyle\,\pm .0004}$ \\
\tted\texttt{[kumaraswamy]} & $-0.5867{\scriptstyle\,\pm .0002}$ & $-0.5809{\scriptstyle\,\pm .0003}$ & $-0.5779{\scriptstyle\,\pm .0004}$ & $-0.5747{\scriptstyle\,\pm .0007}$ & $-0.5721{\scriptstyle\,\pm .0006}$ \\
\tted & $\mathbf{-0.5849}{\scriptstyle\,\pm .0002}$ & $\mathbf{-0.5792}{\scriptstyle\,\pm .0004}$ & $\mathbf{-0.5760}{\scriptstyle\,\pm .0005}$ & $\mathbf{-0.5724}{\scriptstyle\,\pm .0006}$ & $\mathbf{-0.5700}{\scriptstyle\,\pm .0004}$ \\
\midrule
\multicolumn{6}{l}{\emph{Test deviance explained}} \\
\tted\texttt{[no-warp]} & $0.0999{\scriptstyle\,\pm .0002}$ & $0.1148{\scriptstyle\,\pm .0002}$ & $0.1228{\scriptstyle\,\pm .0002}$ & $0.1282{\scriptstyle\,\pm .0002}$ & $0.1332{\scriptstyle\,\pm .0003}$ \\
\tted\texttt{[shift]} & $0.1116{\scriptstyle\,\pm .0004}$ & $0.1267{\scriptstyle\,\pm .0004}$ & $0.1348{\scriptstyle\,\pm .0010}$ & $0.1428{\scriptstyle\,\pm .0010}$ & $0.1491{\scriptstyle\,\pm .0010}$ \\
\tted\texttt{[kumaraswamy]} & $0.1125{\scriptstyle\,\pm .0003}$ & $0.1286{\scriptstyle\,\pm .0005}$ & $0.1370{\scriptstyle\,\pm .0013}$ & $0.1462{\scriptstyle\,\pm .0018}$ & $0.1537{\scriptstyle\,\pm .0014}$ \\
\tted & $\mathbf{0.1174}{\scriptstyle\,\pm .0004}$ & $\mathbf{0.1333}{\scriptstyle\,\pm .0007}$ & $\mathbf{0.1424}{\scriptstyle\,\pm .0014}$ & $\mathbf{0.1525}{\scriptstyle\,\pm .0015}$ & $\mathbf{0.1595}{\scriptstyle\,\pm .0011}$ \\
\midrule
\multicolumn{6}{l}{\emph{Test variance explained}} \\
\tted\texttt{[no-warp]} & $0.0759{\scriptstyle\,\pm .0002}$ & $0.0916{\scriptstyle\,\pm .0002}$ & $0.0987{\scriptstyle\,\pm .0002}$ & $0.1039{\scriptstyle\,\pm .0003}$ & $0.1088{\scriptstyle\,\pm .0003}$ \\
\tted\texttt{[shift]} & $0.0856{\scriptstyle\,\pm .0003}$ & $0.1018{\scriptstyle\,\pm .0003}$ & $0.1099{\scriptstyle\,\pm .0010}$ & $0.1180{\scriptstyle\,\pm .0010}$ & $0.1246{\scriptstyle\,\pm .0009}$ \\
\tted\texttt{[kumaraswamy]} & $0.0861{\scriptstyle\,\pm .0003}$ & $0.1030{\scriptstyle\,\pm .0005}$ & $0.1120{\scriptstyle\,\pm .0013}$ & $0.1215{\scriptstyle\,\pm .0019}$ & $0.1290{\scriptstyle\,\pm .0014}$ \\
\tted & $\mathbf{0.0900}{\scriptstyle\,\pm .0003}$ & $\mathbf{0.1076}{\scriptstyle\,\pm .0006}$ & $\mathbf{0.1175}{\scriptstyle\,\pm .0016}$ & $\mathbf{0.1277}{\scriptstyle\,\pm .0016}$ & $\mathbf{0.1352}{\scriptstyle\,\pm .0012}$ \\
\bottomrule
\end{tabular}
\caption{Warp ablation on the primate motor cortex data: held-out performance by rank (mean $\pm$ SEM over 10 seeds; higher is better). Best per rank in bold.}
\label{tab:ablation_primate_motor_cortex_test}
\end{table}

\begin{table}[H]
\centering
\footnotesize
\setlength{\tabcolsep}{3pt}
\begin{tabular}{lrrrrr}
\toprule
 & $R=1$ & $R=3$ & $R=5$ & $R=7$ & $R=9$ \\
\midrule
\multicolumn{6}{l}{\emph{Test log predictive density}} \\
\tted\texttt{[no-warp]} & $-0.1776{\scriptstyle\,\pm .0002}$ & $-0.1729{\scriptstyle\,\pm .0002}$ & $-0.1717{\scriptstyle\,\pm .0002}$ & $-0.1708{\scriptstyle\,\pm .0002}$ & $-0.1701{\scriptstyle\,\pm .0002}$ \\
\tted\texttt{[shift]} & $\mathbf{-0.1768}{\scriptstyle\,\pm .0002}$ & $\mathbf{-0.1721}{\scriptstyle\,\pm .0002}$ & $\mathbf{-0.1709}{\scriptstyle\,\pm .0002}$ & $-0.1703{\scriptstyle\,\pm .0002}$ & $-0.1697{\scriptstyle\,\pm .0002}$ \\
\tted\texttt{[kumaraswamy]} & $-0.1770{\scriptstyle\,\pm .0002}$ & $\mathbf{-0.1721}{\scriptstyle\,\pm .0002}$ & $\mathbf{-0.1709}{\scriptstyle\,\pm .0002}$ & $\mathbf{-0.1702}{\scriptstyle\,\pm .0002}$ & $\mathbf{-0.1695}{\scriptstyle\,\pm .0002}$ \\
\tted & $-0.1771{\scriptstyle\,\pm .0002}$ & $\mathbf{-0.1721}{\scriptstyle\,\pm .0002}$ & $\mathbf{-0.1709}{\scriptstyle\,\pm .0002}$ & $\mathbf{-0.1702}{\scriptstyle\,\pm .0002}$ & $-0.1696{\scriptstyle\,\pm .0002}$ \\
\midrule
\multicolumn{6}{l}{\emph{Test deviance explained}} \\
\tted\texttt{[no-warp]} & $0.1564{\scriptstyle\,\pm .0004}$ & $0.1895{\scriptstyle\,\pm .0004}$ & $0.1990{\scriptstyle\,\pm .0005}$ & $0.2053{\scriptstyle\,\pm .0006}$ & $0.2107{\scriptstyle\,\pm .0004}$ \\
\tted\texttt{[shift]} & $\mathbf{0.1621}{\scriptstyle\,\pm .0007}$ & $\mathbf{0.1963}{\scriptstyle\,\pm .0005}$ & $0.2046{\scriptstyle\,\pm .0005}$ & $0.2094{\scriptstyle\,\pm .0006}$ & $0.2140{\scriptstyle\,\pm .0005}$ \\
\tted\texttt{[kumaraswamy]} & $0.1603{\scriptstyle\,\pm .0008}$ & $0.1959{\scriptstyle\,\pm .0007}$ & $0.2045{\scriptstyle\,\pm .0004}$ & $\mathbf{0.2099}{\scriptstyle\,\pm .0005}$ & $\mathbf{0.2147}{\scriptstyle\,\pm .0006}$ \\
\tted & $0.1601{\scriptstyle\,\pm .0009}$ & $0.1959{\scriptstyle\,\pm .0006}$ & $\mathbf{0.2047}{\scriptstyle\,\pm .0006}$ & $0.2096{\scriptstyle\,\pm .0005}$ & $0.2139{\scriptstyle\,\pm .0007}$ \\
\midrule
\multicolumn{6}{l}{\emph{Test variance explained}} \\
\tted\texttt{[no-warp]} & $0.0629{\scriptstyle\,\pm .0005}$ & $0.0782{\scriptstyle\,\pm .0002}$ & $0.0842{\scriptstyle\,\pm .0003}$ & $0.0871{\scriptstyle\,\pm .0004}$ & $0.0895{\scriptstyle\,\pm .0003}$ \\
\tted\texttt{[shift]} & $\mathbf{0.0664}{\scriptstyle\,\pm .0006}$ & $\mathbf{0.0853}{\scriptstyle\,\pm .0003}$ & $\mathbf{0.0891}{\scriptstyle\,\pm .0003}$ & $\mathbf{0.0910}{\scriptstyle\,\pm .0004}$ & $\mathbf{0.0926}{\scriptstyle\,\pm .0004}$ \\
\tted\texttt{[kumaraswamy]} & $0.0653{\scriptstyle\,\pm .0008}$ & $0.0846{\scriptstyle\,\pm .0004}$ & $0.0885{\scriptstyle\,\pm .0004}$ & $0.0905{\scriptstyle\,\pm .0003}$ & $0.0924{\scriptstyle\,\pm .0004}$ \\
\tted & $0.0549{\scriptstyle\,\pm .0101}$ & $0.0850{\scriptstyle\,\pm .0003}$ & $\mathbf{0.0891}{\scriptstyle\,\pm .0004}$ & $0.0908{\scriptstyle\,\pm .0004}$ & $0.0922{\scriptstyle\,\pm .0005}$ \\
\bottomrule
\end{tabular}
\caption{Warp ablation on the orbitofrontal cortex data: held-out performance by rank (mean $\pm$ SEM over 10 seeds; higher is better). Best per rank in bold.}
\label{tab:ablation_ofc_test}
\end{table}

\begin{table}[H]
\centering
\footnotesize
\setlength{\tabcolsep}{3pt}
\begin{tabular}{lrrrrr}
\toprule
 & $R=1$ & $R=3$ & $R=5$ & $R=7$ & $R=9$ \\
\midrule
\multicolumn{6}{l}{\emph{Test log predictive density}} \\
\tted\texttt{[no-warp]} & $\mathbf{-0.2331}{\scriptstyle\,\pm .0001}$ & $\mathbf{-0.2306}{\scriptstyle\,\pm .0001}$ & $-0.2289{\scriptstyle\,\pm .0001}$ & $-0.2280{\scriptstyle\,\pm .0001}$ & $-0.2274{\scriptstyle\,\pm .0001}$ \\
\tted\texttt{[shift]} & $-0.2333{\scriptstyle\,\pm .0002}$ & $\mathbf{-0.2306}{\scriptstyle\,\pm .0001}$ & $-0.2286{\scriptstyle\,\pm .0001}$ & $-0.2276{\scriptstyle\,\pm .0001}$ & $-0.2269{\scriptstyle\,\pm .0001}$ \\
\tted\texttt{[kumaraswamy]} & $-0.2336{\scriptstyle\,\pm .0002}$ & $-0.2307{\scriptstyle\,\pm .0001}$ & $-0.2286{\scriptstyle\,\pm .0001}$ & $-0.2275{\scriptstyle\,\pm .0001}$ & $-0.2268{\scriptstyle\,\pm .0001}$ \\
\tted & $-0.2338{\scriptstyle\,\pm .0002}$ & $\mathbf{-0.2306}{\scriptstyle\,\pm .0001}$ & $\mathbf{-0.2283}{\scriptstyle\,\pm .0001}$ & $\mathbf{-0.2272}{\scriptstyle\,\pm .0001}$ & $\mathbf{-0.2265}{\scriptstyle\,\pm .0001}$ \\
\midrule
\multicolumn{6}{l}{\emph{Test deviance explained}} \\
\tted\texttt{[no-warp]} & $\mathbf{0.3269}{\scriptstyle\,\pm .0004}$ & $\mathbf{0.3395}{\scriptstyle\,\pm .0006}$ & $0.3480{\scriptstyle\,\pm .0002}$ & $0.3525{\scriptstyle\,\pm .0002}$ & $0.3554{\scriptstyle\,\pm .0002}$ \\
\tted\texttt{[shift]} & $0.3257{\scriptstyle\,\pm .0007}$ & $\mathbf{0.3395}{\scriptstyle\,\pm .0002}$ & $0.3493{\scriptstyle\,\pm .0003}$ & $0.3545{\scriptstyle\,\pm .0002}$ & $0.3582{\scriptstyle\,\pm .0003}$ \\
\tted\texttt{[kumaraswamy]} & $0.3241{\scriptstyle\,\pm .0008}$ & $0.3386{\scriptstyle\,\pm .0003}$ & $0.3493{\scriptstyle\,\pm .0003}$ & $0.3549{\scriptstyle\,\pm .0002}$ & $0.3585{\scriptstyle\,\pm .0003}$ \\
\tted & $0.3235{\scriptstyle\,\pm .0008}$ & $0.3394{\scriptstyle\,\pm .0003}$ & $\mathbf{0.3508}{\scriptstyle\,\pm .0004}$ & $\mathbf{0.3563}{\scriptstyle\,\pm .0002}$ & $\mathbf{0.3600}{\scriptstyle\,\pm .0003}$ \\
\midrule
\multicolumn{6}{l}{\emph{Test variance explained}} \\
\tted\texttt{[no-warp]} & $\mathbf{0.1831}{\scriptstyle\,\pm .0005}$ & $\mathbf{0.1910}{\scriptstyle\,\pm .0004}$ & $0.1959{\scriptstyle\,\pm .0002}$ & $0.1988{\scriptstyle\,\pm .0002}$ & $0.2011{\scriptstyle\,\pm .0003}$ \\
\tted\texttt{[shift]} & $0.1811{\scriptstyle\,\pm .0012}$ & $0.1905{\scriptstyle\,\pm .0002}$ & $0.1968{\scriptstyle\,\pm .0003}$ & $0.2018{\scriptstyle\,\pm .0003}$ & $0.2040{\scriptstyle\,\pm .0004}$ \\
\tted\texttt{[kumaraswamy]} & $0.1798{\scriptstyle\,\pm .0011}$ & $0.1901{\scriptstyle\,\pm .0003}$ & $0.1971{\scriptstyle\,\pm .0003}$ & $0.2022{\scriptstyle\,\pm .0003}$ & $0.2042{\scriptstyle\,\pm .0004}$ \\
\tted & $0.1794{\scriptstyle\,\pm .0011}$ & $0.1905{\scriptstyle\,\pm .0002}$ & $\mathbf{0.1984}{\scriptstyle\,\pm .0003}$ & $\mathbf{0.2035}{\scriptstyle\,\pm .0003}$ & $\mathbf{0.2058}{\scriptstyle\,\pm .0003}$ \\
\bottomrule
\end{tabular}
\caption{Warp ablation on the rat motor cortex data: held-out performance by rank (mean $\pm$ SEM over 10 seeds; higher is better). Best per rank in bold.}
\label{tab:ablation_rat_motor_cortex_test}
\end{table}

\subsection{Evaluation Metrics}
\label{appendix:section:evaluation_metrics}
We evaluated all methods on the held-out spike counts with three metrics. For a spike tensor $\X{}$, we denote the average spiking rate of the data set by $\mathcal{X}_{0}$ and the mean estimates of a tensor decomposition model by $\hat{\mathcal{X}}$.

\subsubsection{Variance Explained}
The variance explained (VE) is
\begin{align}
    VE &= 1 - \frac{\sum_{k,n,t} ( \hat{\mathcal{X}}_{ktn} - \X{ktn})^2}{\sum_{k,t,n}(\mathcal{X}_0 - \X{ktn} )^2}.
\end{align}

\subsubsection{Deviance Explained}
The deviance explained (DE) is the reduction in Poisson deviance relative to the constant rate $\mathcal{X}_0$,
\begin{align}
    DE &= 1 - \frac{\sum_{k,t,n} (\X{ktn} \log \X{ktn}/ \hat{\mathcal{X}}_{ktn} + \hat{\mathcal{X}}_{ktn} - \X{ktn})}{\sum_{k,t,n} (\X{ktn} \log \X{ktn}/ \mathcal{X}_{0} + \mathcal{X}_{0} - \X{ktn})}.
\end{align}

\subsubsection{Log Predictive Density}
For the probabilistic methods (VBGCP and \tted), we additionally report the \textit{log predictive density} (LPD) of the held-out spike counts. Denoting the set of held-out entries by $\mathcal{D}_{\text{test}}$ and the logistic function by $\sigma(x) = 1/(1+e^{-x})$,
\begin{align}
    \text{LPD} = \frac{1}{|\mathcal{D}_{\text{test}}|} \sum_{(k,t,n) \in \mathcal{D}_{\text{test}}} \log \E[q]{\text{NB}\big(\X{ktn} \,|\, \xi, \sigma(\F{ktn})\big)},
\end{align}
where $\text{NB}(\cdot)$ is the negative binomial likelihood in \eqref{eq:likelihood} and $q$ is the variational posterior. Unlike the plug-in log-likelihood, which evaluates the likelihood at the posterior mean $\E[q]{\F{ktn}}$, the LPD averages the likelihood over the posterior uncertainty in each logit $\F{ktn} = \W{ktn} + \cO{ktn}$. Since the offset is independent of the low-rank term under the mean-field posterior, we approximate $q(\F{ktn})$ by a Gaussian with matching first two moments,
\begin{align}
    q(\F{ktn}) &\approx \cali{N}\big(m_{ktn}, s_{ktn}^2\big), \nonumber \\
    m_{ktn} &= \E[q]{\W{ktn}} + \E[q]{\cO{ktn}}, \nonumber \\
    s_{ktn}^2 &= \text{Var}_q[\W{ktn}] + \text{Var}_q[\cO{ktn}],
\end{align}
where both moments are available in closed form. The resulting one-dimensional integral is computed with $J = 20$-point Gauss--Hermite quadrature \citep{abramowitz1948handbook} with nodes $x_j$ and weights $w_j$, evaluated in log space for numerical stability,
\begin{align}
    &\log \E[q]{\text{NB}\big(\X{ktn} \,|\, \xi, \sigma(\F{ktn})\big)} \nonumber \\
    &\quad \approx \log \sum_{j=1}^{J} \frac{w_j}{\sqrt{\pi}} \, \text{NB}\big(\X{ktn} \,|\, \xi, \sigma(m_{ktn} + \sqrt{2}\, s_{ktn}\, x_j)\big).
\end{align}

\subsection{Hyperparameter selection}
\label{appendix:section:hyperparameters}
For the real-world data sets, we selected the shape and rate parameters $\alpha_0, \beta_0$ of the gamma priors on the ARD precisions of \tted\ and VBGCP from the candidates $(\alpha_0, \beta_0) \in \{(100, 1), (10, 1), (1, 1), (10^{-6}, 10^{-6}), (1, 10), (1, 100)\}$ by the log predictive density on a validation set of 10\% of the spike counts drawn from the training entries. For the synthetic data, we did not select them and used the non-informative prior $(10^{-6}, 10^{-6})$ for both methods. \tstd\ was run with the default hyperparameters of its \texttt{tensortools} implementation, except for the maximum shift, which we set to $c_{\max} = 0.5$ as for \tted. The remaining settings of \tted, including the initialization and the number of iterations, are given in Appendix~\ref{appendix:subsec:inference_algorithm}.

\subsection{Experiment platform}

For the experiments we conducted, we used a compute cluster. The nodes had AMD
EPYC 7543P processors. Individual jobs used 4--16 cores and 4--16 GB of memory.

\subsection{Matching Inferred to Ground-Truth Components}
\label{appendix:section:component_matching}
The CP decomposition \eqref{eq:cp} identifies components only up to permutation, sign, and scale, and thus we match the inferred components to the ground truth before comparing them. Let $\bold{u}^*_r \in \bb{R}^K$, $\bold{v}^*_r \in \bb{R}^{KT}$, and $\bold{w}^*_r \in \bb{R}^N$, $r = 1, \dots, R^*$, denote the ground-truth trial, temporal, and neuron factors, and let $\hat{\bold{u}}_s = \E[q]{\bold{u}_s}$, $\{\hat{\bold{v}}_{ks} = \E[q]{\bold{v}_{ks}}\}_{k=1}^{K}$, and $\hat{\bold{w}}_s = \E[q]{\bold{w}_s}$, $s = 1, \dots, R$, denote the posterior mean trial, aligned temporal, and neuron factors of the fitted model. We first discard the components pruned by ARD, retaining the set $\cali{S}$ of components whose magnitude,
\begin{align}
    \gamma_s = \|\hat{\bold{u}}_s\| \, \Big( \sum_{k=1}^{K} \|\hat{\bold{v}}_{ks}\|^2 \Big)^{1/2} \|\hat{\bold{w}}_s\|,
\end{align}
exceeds $10^{-3} \max_{s'} \gamma_{s'}$. We then solve the linear assignment problem
\begin{align}
    \pi^* = \arg\max_{\pi} \sum_{r=1}^{R^*} \prod_{\bold{a} \in \{\bold{u}, \bold{v}, \bold{w}\}} \frac{\big| \langle \bold{a}^*_r, \hat{\bold{a}}_{\pi(r)} \rangle \big|}{\|\bold{a}^*_r\| \, \|\hat{\bold{a}}_{\pi(r)}\|},
\end{align}
where $\hat{\bold{v}}_{s} = \mathrm{vec}([\hat{\bold{v}}_{1s}, \dots, \hat{\bold{v}}_{Ks}]) \in \bb{R}^{KT}$ stacks the temporal factors of all trials (for models with a single temporal factor per component, it is repeated across the $K$ trials). We maximize over one-to-one maps $\pi$ from the ground-truth components to $\cali{S}$ with the Hungarian algorithm (\texttt{linear\_sum\_assignment} in SciPy). Surplus inferred components are matched to zero-padded ground-truth components.

%% file: sections/appendix/state_space_construction.tex
\section{State Space Construction for Aligned
Temporal Factors} \label{appendix:state_space_construction}
Prior works  \citep{hartikainen2010kalman, sarkka2013spatiotemporal, chang2020fast} have identified classes of temporal Gaussian processes that admit a dual representation where the process is the solution of a linear stochastic differential equation~(SDE). Furthermore, these works have shown that these SDEs can be discretized into a state space and solved using standard filtering and smoothing techniques. In this section, we show complete steps for transforming the \textit{aligned temporal} factors with a set of independent Gaussian processes into their equivalent linear SDEs.

Consider a temporal function $f(t)$ drawn from a Gaussian process distribution with a stationary Mat\'{e}rn kernel.  With $t, t'$ denoting the two points in the function with absolute distance $\tau = |t-t'|$, the general form of a Mat\'{e}rn kernel is given as,
\begin{align}
    \kappa(t, t') = \kappa(\tau) = \sigma^2 \frac{2^{1-\nu}}{\Gamma(\nu)} \left ( \frac{\sqrt{2\nu} \tau}{\ell} \right )^\nu K_\nu \left ( \frac{\sqrt{2\nu} \tau}{\ell} \right )
\end{align}

where $\sigma^2$ and $\ell$ denote the marginal variance and lengthscale parameters. $\nu$ denotes the smoothness parameter, and $K_\nu$ is the modified Bessel function of the second kind \citep{abramowitz1948handbook}. The function can be further simplified for half-integer choices, $\nu = \{ \frac{1}{2}, \frac{3}{2}, \frac{5}{2} ...\}$,

\begin{align}
\kappa_{\nu = \frac{1}{2}}(\tau) &= \sigma ^{2}\exp \left(-{\frac {\tau}{\ell }}\right) \\
\kappa_{\nu = \frac{3}{2}}(\tau) &= \sigma^2  \left ( 1 + \frac{\sqrt{3}\tau}{\ell} \right ) \exp \left ( - \frac{\sqrt{3} \tau}{\ell} \right ) \\
\kappa_{\nu = \frac{5}{2}}(\tau) &= \sigma ^{2}\left(1+{\frac {{\sqrt {5}}\tau}{\ell }}+{\frac {5\tau^{2}}{3\ell ^{2}}}\right)\exp \left(-{\frac {{\sqrt {5}}\tau}{\ell }}\right)
\end{align}

In this work, we set the marginal variance $\sigma^2$ to 1. This constraint allows the other factors to determine the magnitude of the signal. In addition, we used $\nu = \frac{3}{2}$ in our experiments.

\textbf{Mat\'{e}rn-}($\nu=\frac{3}{2}$)  \textbf{as  a solution to linear time-invariant SDE}
Consider the following linear time-invariant stochastic differential equation \citep{sarkka2019applied}
\begin{align}
    \frac{d\bold{f}(t)}{dt} &= \bold{F} \bold{f}(t) + \bold{L} w(t),\quad
    \bold{f}(t) = \begin{bmatrix}
        f(t) \\
        f'(t)
    \end{bmatrix}, \\
    \quad f(t) &= \bold{h}^\top \bold{f}(t), \quad \bold{h} = \begin{bmatrix}
        1 \\
        0
    \end{bmatrix}
\end{align}

where $w(t)$ represents a scalar white noise process with spectral density $q_c = 4 \sigma^2 (\sqrt{3}/\ell)^3$, feedback matrix $\bold{F} \in \mathbb{R}^{2 \times 2}$ and noise effect matrix $\bold{L}$. $\bold{h}$ is called the measurement model, which extracts the function $f$ from the state $\bold{f}$.

For careful choices of dynamics parameters $\bold{F}, \bold{L}$ and initial condition $\bold{P}_0$ (set to the stationary state covariance  $P_\infty$, see \citep[Eqn. 3.10]{solin2016stochastic}), the solution for the above SDE is a process $f(t)$ with a Mat\'{e}rn-$\frac{3}{2}$ covariance function \citep{sarkka2019applied}.
\begin{align}
    \bold{F} &= \begin{bmatrix}
        0 & 1  \\
        -(\frac{\sqrt{3}}{\ell})^2 & -2(\frac{\sqrt{3}}{\ell})
    \end{bmatrix}, \quad
    \bold{L} = \begin{bmatrix}
        0 \\
        1
    \end{bmatrix}, \\
    \bold{P}_0 &:= \bold{P}_\infty = \begin{bmatrix}
        \sigma^2 & 0 \\
        0 & \sigma^2 (\frac{\sqrt{3}}{\ell})^2
    \end{bmatrix}
\end{align}

\textbf{Discretization of SDE into state-space model }

While the continuous-time form of the above SDE is well-suited for model specification, we often deal with discrete-time inputs. We can transform the SDE into a state-space model from  discrete inputs \citep{solin2016stochastic}. Denoting the state at time $t_z$ by $\bold{f}_z = \bold{f}(t_z) $, the discretized model is 
\begin{align}
    \bold{f}_z = \bold{A}_{z-1} \bold{f}_{z-1} + \bold{q}_{z-1} \text{ where }  \bold{q}_{z-1} \sim \mathcal{N}(\bold{0}, \bold{Q}_{z-1})
\end{align}
where $\bold{A}_{z-1}$ denotes the transition matrix from state $z-1$ to $z$. And $\bold{q}_{z-1}$ is a sample process noise drawn from a zero-mean Gaussian distribution with noise covariance $\bold{Q}_{z-1}$. The transition matrix and the noise covariance  are given by,

\begin{align}
    \bold{A}_{z-1} &= \exp(\bold{F}\Delta t_{z-1}) \text{ where } \Delta t_z = t_z - t_{z-1} \\
    \bold{Q}_{z-1} &= \bold{P}_\infty - \bold{A}_{z-1} \bold{P}_\infty \bold{A}_{z-1}^\top
\end{align}

where $\exp$ is the matrix exponential and $\bold{P}_\infty$ is the stationary covariance matrix.

\textbf{Constructing aligned temporal factors as a stack of state-space models}

Recall the prior on the aligned temporal factors \eqref{eq:gp-prior}. Each function $f_r$ is an independent Mat\'{e}rn-$\frac{3}{2}$ Gaussian process with lengthscale $\ell_r$. Therefore, using the above state-space formulation, we can represent each function $f_r(t_z)$ with its state space analog denoted by $\bold{f}_{r,z} = \bold{f}_r (t_z)$.

\begin{align}
    \bold{f}_{r,z} &= \bold{A}_{r,z-1} \bold{f}_{r,z-1} + \bold{q}_{r,z-1}, \quad \bold{q}_{r,z-1} \sim \mathcal{N}(\bold{0}, \bold{Q}_{r,z-1}) \\
    \bold{A}_{r, z-1} &= \exp(\bold{F}_r\Delta t_{z-1}), \quad \Delta t_z = t_z - t_{z-1} \\
    \bold{Q}_{r,z-1} &= \bold{P}_{r,\infty} - \bold{A}_{r,z-1} \bold{P}_{r,\infty} \bold{A}_{r,z-1}^\top \\
    f_r(t_z) &= \bold{h}^\top \bold{f}_{r,z}
\end{align}

With slight abuse of notation,
 we stack the state at time $t_z$ for $R$ aligned temporal state-space models,  $\bold{f}_z = \begin{bmatrix}
     \bold{f}_{1,z}^\top & \bold{f}_{2,z}^\top & \cdots & \bold{f}_{R,z}^\top
 \end{bmatrix}^\top$. %
 \begin{align}
    \bold{A}_{z-1} &= \text{blkdiag}(\bold{A}_{1, z-1}, \bold{A}_{2, z-1} \cdots \bold{A}_{R, z-1} ) \\
     \bold{Q}_{z-1} &= \text{blkdiag}(\bold{Q}_{1, z-1}, \bold{Q}_{2, z-1} \cdots \bold{Q}_{R, z-1} ) \\
     \bold{P}_{\infty} &= \text{blkdiag}(\bold{P}_{1, \infty}, \bold{P}_{2, \infty} \cdots \bold{P}_{R, \infty} )
 \end{align}

where $\text{blkdiag}$ represents the block matrix diagonal operation.

Hence, the conditional distribution of the stacked state is $\bold{f}_z \mid \bold{f}_{z-1} \sim \mathcal{N}(\bold{A}_{z-1} \bold{f}_{z-1}, \bold{Q}_{z-1})$, with $\bold{f}_1 \sim \mathcal{N}(\bold{0}, \bold{P}_\infty)$.

%% file: sections/appendix/updates.tex
\section{Variational Updates} \label{appendix:variational_updates}
\subsection{Khatri-Rao product}

The Khatri-Rao product of two matrices, with matching columns, $A \in \mathbb{R}^{I_1\times J}$ and $B{} \in \mathbb{R}^{I_2\times J}$, denoted as $A \odot B \in \mathbb{R}^{I_1I_2 \times J}$, is defined as,
\begin{align}
    A \odot B = \begin{bmatrix}
        A_{:1} \otimes B_{:1} &  A_{:2} \otimes B_{:2} & \cdots  & A_{:J} \otimes B_{:J}
    \end{bmatrix}
\end{align}

\subsection{Augmented likelihood }
\label{appendix:augmented_likelihood}
Recall that the likelihood of the spike counts \eqref{eq:likelihood} is conditionally independent and given by,
\begin{align}
    P(\X{ktn} &| \xi, \W{ktn}, \cO{ktn}) \nonumber \\
    & = \text{NB}(\xi, p_{ktn}) = \frac{\Gamma(\xi + \X{ktn})}{\X{ktn}! \Gamma(\xi)} (1 - p_{ktn})^\xi p_{ktn}^{\X{ktn}}
\end{align}

where $p_{ktn} = 1/(1 + \exp(-( {\W{ktn}} + {\cO{ktn}})))$ denotes the success probability and $\Gamma$ represents the gamma function.

Equivalently, denoting $\F{ktn} = \W{ktn} + \cO{ktn}$
\begin{align}
    P(\X{ktn} &| \xi, \W{ktn}, \cO{ktn}) \nonumber \\
    & = \frac{\Gamma(\xi + \X{ktn})}{\X{ktn}! \Gamma(\xi)} \frac{\exp(\F{ktn})^{\X{ktn}}}{(1 + \exp(\F{ktn}))^{(\X{ktn} + \xi)}}
\end{align}

Using an integral identity \citep{polson2013bayesian}, the above exponential term can be expressed as a marginalization of a P\'olya-gamma variable,

\begin{align}
    \tfrac{\exp(\F{ktn})^{\X{ktn}}}{(1 + \exp(\F{ktn}))^{(\X{ktn} + \xi)}}  &= 2^{-(\X{ktn} + \xi)} \exp \left ( \F{ktn}\tfrac{(\X{ktn} - \xi)}{2}  \right) \nonumber \\
    &\quad \times \int_0^\infty \exp (-\tfrac{\U{ktn}}{2} \F{ktn}^2 ) \nonumber \\
    &\quad \times \text{PG}(\U{ktn}| \X{ktn} + \xi, 0) d\U{ktn}
\end{align}

\textbf{Augmented likelihood w.r.t. $\U{ktn}$}
Similarly, removing terms with no $\U{ktn}$ dependence, the augmented likelihood w.r.t. $\U{ktn}$ can be expressed as,

\begin{align}
    P(\X{ktn} | \xi, \W{ktn}, \cO{ktn}, \U{ktn}) &\propto \exp \left ( - \frac{\U{ktn}}{2} \F{ktn}^2  \right) \nonumber \\
    &\quad \times \text{PG}(\U{ktn}| \X{ktn} + \xi, 0) \label{appendix:eq:augmented_likelihood:auxililiary}
\end{align}

\textbf{Augmented likelihood w.r.t. $\F{ktn}$}

Using the above equivalence, the augmented likelihood w.r.t. $\F{ktn}$ can be expressed as,

\begin{align}
     P(\X{ktn} | \xi, \W{ktn}, & \cO{ktn}, \U{ktn}) \nonumber \\
     &\propto \exp \left ( \F{ktn}\tfrac{(\X{ktn} - \xi)}{2} - \tfrac{\U{ktn}}{2} \F{ktn}^2  \right) \nonumber\\
     \intertext{Completing the square w.r.t. $\F{ktn}$, this can be simplified as} \nonumber \\
     &\propto \exp({ - \tfrac{\U{ktn}}{2} ( \F{ktn} - \tfrac{\X{ktn} - \xi}{2 \U{ktn}})^2}) \label{appendix:eq:augmented_likelihood}
\end{align}

The above expression can be recognized as an unnormalized Gaussian density with pseudo observation $\frac{\X{ktn} - \xi}{2 \U{ktn}}$, mean $\F{ktn}$, and precision $\U{ktn}$. This augmented likelihood can be rewritten as,
\begin{align}
    P(\X{ktn} &| \xi, \W{ktn}, \cO{ktn}, \U{ktn} ) \nonumber \\
    &\propto \exp({ - \tfrac{\U{ktn}}{2} ( \F{ktn} - \tfrac{\X{ktn} - \xi}{2 \U{ktn}})^2}) \\
    \Leftrightarrow P (\X{} | \bold{Z}, \xi) & \propto \prod_{k,t,n} \exp\Big( - \tfrac{\U{ktn}}{2} \big( \sum_r \bold{U}_{kr} \bold{V}_{ktr}\bold{W}_{nr} \nonumber \\
    &\hspace{9em}+ \bold{o}_n - \tfrac{\X{ktn} - \xi}{2 \U{ktn}}\big)^2 \Big)
\end{align}

Figure~\ref{fig:graphical_model} shows the graphical model of \tted\ with the auxiliary P\'{o}lya-gamma variables.
\input{sections/graphical_model}

\subsection{E-step}

\textbf{ELBO:}
Omitting the dependence on the model parameters, the evidence lower bound is given by,

\begin{align}
    \log P(\X{}) \geq \E[q]{ \log P(\X{} |  \bold{Z}, \xi)} - \KL{q(\bold{Z}) || P(\bold{Z} | \omega, \bs{\theta})} := \mathcal{L}  \label{eq:appendix:elbo}
\end{align}

with a joint prior distribution,

\begin{align}
    P(\bold{Z} | &\omega, \bs{\theta})  \nonumber \\
    &=
    P(\{\bold{V}_k\}_{k=1}^{K} | \bs{\theta}, \omega)
    \prod_{k=1}^{K} P(\bold{U}_k | \bs{\lambda})
    \prod_{n=1}^{N} P(\bold{W}_n | \bs{\lambda})
    P(\bold{o}_n| \lambda_o) \nonumber \\
    &
    \quad \prod_{r=1}^{R} P(\bs{\lambda}_{r})
    \prod_{k,t,n} P(\U{ktn}) P(\lambda_o)
    \label{eq:appendix:joint_prior}
\end{align}

In the following, we show steps to derive E-step variational updates for each model variable.

\subsubsection{Updates for trial factors}
Let $\Y{ktn} :=  \frac{\X{ktn} - \xi}{2 \U{ktn}} - \bold{o}_n$. Using $\sum_r \bold{U}_{kr} \bold{V}_{ktr}\bold{W}_{nr} =   \bold{U}_{k:} (\bold{V}_{kt:} \odot  \bold{W}_{n:} )^\top$, where $\odot$ denotes the Khatri-Rao product, we further define
\begin{align}
    \Delta_{ktn} &:= \bold{U}_{k:} (\bold{V}_{kt:} \odot  \bold{W}_{n:} )^\top -  \Y{ktn}, \nonumber \\
    \Phi_{ktn} &:= (\bold{V}_{kt:} \odot  \bold{W}_{n:} )^\top  (\bold{V}_{kt:} \odot  \bold{W}_{n:} ), \nonumber \\
    \Psi_{ktn} &:= (\bold{V}_{kt:} \odot  \bold{W}_{n:}  )^\top. \nonumber
\end{align}
We first rewrite the augmented likelihood,
\begin{align}
    P (\X{} | \bold{Z}, \xi) & \propto \prod_{k,t,n}  \exp \left \{ -\frac{1}{2} \Delta_{ktn} \U{ktn} \Delta_{ktn}^\top \right \} \nonumber \\
    & \propto \prod_{k,t,n}  \exp \left \{ - \frac{1}{2} \bold{U}_{k:} \Phi_{ktn} \U{ktn} \bold{U}_{k:}^\top \right. \nonumber \\
    &\hspace{4em} \left. +   \bold{U}_{k:} \Psi_{ktn} \U{ktn}\Y{ktn}  \right \}  \nonumber \\
    & \propto \prod_{k}  \exp \left \{   -\frac{1}{2}\bold{U}_{k:} \left ( \sum_{t,n} \Phi_{ktn} \U{ktn} \right ) \bold{U}_{k:}^\top \right. \nonumber \\
    &\hspace{4em} \left. +  \bold{U}_{k:} \left ( \sum_{t,n}\Psi_{ktn} \U{ktn} \Y{ktn} \right )   \right \} \nonumber
\end{align}

\begin{align}
    q^*(\bold{U}) &\propto \exp\{\E[q(-\bold{U})]{\log P(\X{}, \bold{Z}, \xi, \bs{\theta}, \omega)} \} \nonumber \\
    &\propto \exp\{ \E{ \log P(\X{}| \bold{Z}, \xi) + \sum_{k=1}^{K} \log P(\bold{U}_k | \bs{\lambda})} \} \nonumber \\
    &\propto \exp \left \{ \sum_{k=1}^{K} \left(   -\frac{1}{2}\bold{U}_{k:} \left ( \sum_{t,n} \E{\Phi_{ktn}} \E{\U{ktn}} + \diag(\E{\bs{\lambda}}) \right ) \right. \right. \nonumber \\
    &\hspace{5em} \left. \left. \bold{U}_{k:}^\top +   \bold{U}_{k:} \left ( \sum_{t,n}\E{\Psi_{ktn}} \E{\U{ktn}\Y{ktn}} \right ) \right ) \right \}
    \nonumber
\end{align}
We recognize the above expression as an unnormalized form of the product of independent Gaussian densities over the factors $\{ \bold{U}_{k:}\}$,
\[
    q^*(\bold{U}_{k:})
    =
    \mathcal{N}\!\left(
    \bold{m}_{U_k},
    \bold{S}_{U_k}
    \right),
    \]
    where the covariance and mean are
    \[
    \bold{S}_{U_k}
    =
    \left(
    \sum_{t,n}
    \mathbb{E}[\Phi_{ktn}]\,\mathbb{E}[\U{ktn}]
    +
    \diag\!\left(\mathbb{E}[\bs{\lambda}]\right)
    \right)^{-1},
    \]
    \[
    \bold{m}_{U_k}
    =
    \bold{S}_{U_k}
    \left(
    \sum_{t,n}
    \mathbb{E}[\Psi_{ktn}]\,
    \mathbb{E}[\U{ktn} \Y{ktn}]\,
    \right).
\]
    Thus the full factor is
\begin{align}
    q^*(\bold{U})=\prod_{k=1}^K q^*(\bold{U}_{k:}). \label{eq:update:U}
\end{align}

\subsubsection{Updates for aligned temporal factors}

Analogously, we define
\begin{align}
    \Phi_{kn} &:= (\bold{U}_{k:} \odot  \bold{W}_{n:} )^\top  (\bold{U}_{k:} \odot  \bold{W}_{n:} ), \nonumber \\
    \Psi_{kn} &:= (\bold{U}_{k:} \odot  \bold{W}_{n:}  )^\top, \nonumber \\
    \Delta_{ktn} &:= \bold{V}_{kt:} (\bold{U}_{k:} \odot  \bold{W}_{n:})^\top -  \Y{ktn}, \nonumber
\end{align}
where, since $\bold{V}_{kt:} (\bold{U}_{k:} \odot  \bold{W}_{n:})^\top = \bold{U}_{k:} (\bold{V}_{kt:} \odot  \bold{W}_{n:} )^\top$, $\Delta_{ktn}$ is the same residual as defined above. We rewrite the augmented likelihood w.r.t. $\bold{V}_{kt:}$ as,
\begin{align}
     P (\X{} | \bold{Z}, \xi)& \propto \prod_{k,t,n}  \exp \left \{ -\frac{1}{2} \Delta_{ktn} \U{ktn} \Delta_{ktn}^\top \right \} \nonumber \\
     & \propto \prod_{k,t,n}  \exp \left \{ - \frac{1}{2} \bold{V}_{kt:} \Phi_{kn} \U{ktn} \bold{V}_{kt:}^\top \right. \nonumber \\
     &\hspace{4em} \left. +   \bold{V}_{kt:} \Psi_{kn} \U{ktn}\Y{ktn}  \right \}  \nonumber \\
    & \propto \prod_{k,t}  \exp \left \{   -\frac{1}{2}\bold{V}_{kt:} \left ( \sum_{n} \Phi_{kn} \U{ktn} \right ) \bold{V}_{kt:}^\top \right. \nonumber \\
    &\hspace{4em} \left. +  \bold{V}_{kt:} \left ( \sum_{n}\Psi_{kn} \U{ktn} \Y{ktn} \right )   \right \} \nonumber
\end{align}

\begin{align}
    q^*(\{\bold{V}_k\}_{k=1}^K) & \propto \exp\{\E[q(-\bold{V})]{\log P(\X{}, \bold{Z}, \xi, \bs{\theta}, \omega)} \} \nonumber \\
    &\propto \exp\{\E{\log P(\X{}| \bold{Z}, \xi)} + \log P(\{\bold{V}_k \} | \bs{\theta}, \omega) \} \label{eq:update:V}
\end{align}
Rather than this joint distribution, we compute the marginal distributions $q^*(\bold{V}_{kt:})$, as described next.

With the product of independent GP priors on $\{f_r\}_{r=1}^R$ and the above Gaussian likelihood w.r.t. $\{ \bold{V}_{kt:} \}$, a naive posterior update would take $O((KTR)^3)$ time. However, here we invoke the state-space equivalent of Gaussian processes described in Appendix~\ref{appendix:state_space_construction}. We denote the warping of the time for the $k$-th trial and $t$-th time step as $t_z = \omega(k,t)$. And we recognize the factors $\bold{V}_{kt:}$ as simply $\bold{H} \bold{f}_z$ where $\bold{f}_z$ represents the $z$-th state in an equivalent linear Gaussian state-space model with a measurement model $\bold{H}$. This equivalence yields an efficient inference based on a standard filtering and smoothing algorithm that yields marginal posteriors $\{q^*(\bold{V}_{kt:})\}$. We further note that this marginal posterior is sufficient as it provides the means of factors and their marginal covariances at each time step, which are the only requirements for the other updates.

\subsubsection{Updates for neuron factors}

W.r.t. $\bold{W}_{n}$, we define
\begin{align}
    \Phi_{kt} &:= ( \bold{U}_{k:} \odot \bold{V}_{kt:} )^\top  ( \bold{U}_{k:} \odot \bold{V}_{kt:} ), \nonumber \\
    \Psi_{kt} &:= ( \bold{U}_{k:} \odot \bold{V}_{kt:}  )^\top, \nonumber \\
    \Delta_{ktn} &:= \bold{W}_{n:} (\bold{U}_{k:} \odot \bold{V}_{kt:} )^\top -  \Y{ktn}, \nonumber
\end{align}
where, since $\bold{W}_{n:} (\bold{U}_{k:} \odot \bold{V}_{kt:} )^\top = \bold{U}_{k:} (\bold{V}_{kt:} \odot  \bold{W}_{n:} )^\top$, $\Delta_{ktn}$ is again the same residual as defined above. We then rewrite the augmented likelihood as
\begin{align}
     P (\X{} | \bold{Z}, \xi) & \propto \prod_{k,t,n}  \exp \left \{ -\frac{1}{2} \Delta_{ktn} \U{ktn} \Delta_{ktn}^\top \right \} \nonumber \\
     & \propto \prod_{k,t,n}  \exp \left \{ -\frac{1}{2} \bold{W}_{n:} \Phi_{kt} \U{ktn} \bold{W}_{n:}^\top \right. \nonumber \\
     &\hspace{4em} \left. +   \bold{W}_{n:} \Psi_{kt} \U{ktn}\Y{ktn}  \right \} \nonumber  \\
     & \propto \prod_{n}  \exp \left \{ -\frac{1}{2} \bold{W}_{n:} \left ( \sum_{k,t} \Phi_{kt} \U{ktn} \right ) \bold{W}_{n:}^\top \right. \nonumber \\
     &\hspace{4em} \left. +   \bold{W}_{n:}  \left ( \sum_{k,t} \Psi_{kt} \U{ktn}\Y{ktn} \right  )  \right \}
\end{align}

\begin{align}
    q^*(\bold{W}) & \propto \exp\{\E[q(-\bold{W})]{\log P(\X{}, \bold{Z}, \xi, \bs{\theta}, \omega)} \} \nonumber \\
    &\propto \exp\{\E{ \log P(\X{}| \bold{Z}, \xi) + \sum_{n=1}^{N} \log  P(\bold{W}_n | \bs{\lambda})} \} \nonumber \\
    &\propto \exp\left \{ \sum_{n=1}^{N}
    -\frac{1}{2} \bold{W}_{n:} \left ( \sum_{k,t} \E{\Phi_{kt}}\E{\U{ktn}} + \diag(\E{\bs{\lambda}}) \right ) \right. \nonumber \\
    &\hspace{5em} \left. \bold{W}_{n:}^\top +   \bold{W}_{n:}  \left ( \sum_{k,t} \E{\Psi_{kt}} \E{\U{ktn}\Y{ktn}} \right )
    \right \}
    \nonumber
\end{align}

The above quadratic expression can be recognized as the unnormalized density of the product of independent Gaussian distributions over factors $\{ \bold{W}_{n:}\}$,

\[
    q^*(\bold{W}_{n:})
    =
    \mathcal{N}\!\left(
    \bold{m}_{W_n},
    \bold{S}_{W_n}
    \right),
\]
    where the covariance and mean are
\[
    \bold{S}_{W_n}
    =
    \left(
    \sum_{k,t}
    \mathbb{E}[\Phi_{kt}]\,\mathbb{E}[\U{ktn}]
    +
    \operatorname{diag}\!\left(\mathbb{E}[\bs{\lambda}]\right)
    \right)^{-1},
\]
    \[
    \bold{m}_{W_n}
    =
    \bold{S}_{W_n}
    \left(
    \sum_{k,t}
    \mathbb{E}[\Psi_{kt}]\,
    \mathbb{E}[\U{ktn} \Y{ktn}]
    \right).
    \]
    Thus the distribution factorizes as
\begin{align}
    q^*(\bold{W})
    =
    \prod_{n=1}^N q^*(\bold{W}_{n:}). \label{eq:update:W}
\end{align}

\subsubsection{Updates for offset  factors}

\begin{align}
    \intertext{Letting $\overline{\W{ktn}} :=  \W{ktn} -  \frac{\X{ktn} - \xi}{2 \U{ktn}} $, we rewrite the augmented likelihood as, }
    P (\X{} | \bold{Z}, \xi) & \propto \prod_{k,t,n}  \exp \Big\{ -\frac{1}{2} \big(
    \overline{\W{ktn}} +  \bold{o}_n  \big) \U{ktn} \nonumber \\
    &\hspace{4em} \big(
    \overline{\W{ktn}} +  \bold{o}_n  \big)^\top \Big\} \nonumber \\
    &\propto \prod_n \exp \bigg\{
    -\frac{1}{2}
    \left( \sum_{k,t} \U{ktn} \right) \bold{o}_n^{2} \nonumber \\
    &\hspace{4em} -
    \bold{o}_n \left( \sum_{k,t} \U{ktn}\,\overline{\W{ktn} }\right) \bigg\}
\end{align}

\begin{align}
    q^*(\bold{o}) & \propto \exp\{\E[q(-\bold{o})]{\log P(\X{}, \bold{Z}, \xi, \bs{\theta}, \omega)} \}  \nonumber\\
    &\propto \exp\{\E{\log P(\X{}| \bold{Z}, \xi) +  \log P(\bold{o} | \lambda_o)} \} \nonumber\\
    & \propto\prod_n \exp \bigg\{
    -\frac{1}{2}
    \left( \sum_{k,t} \E{\U{ktn}} + \E{\lambda_o} \right) \bold{o}_n^{2} \nonumber \\
    &\hspace{4em} -
    \bold{o}_n \left( \sum_{k,t} \E{\U{ktn}\overline{\W{ktn}} }\right) \bigg\}
\end{align}
The above expression can also be recognized as a product of unnormalized Gaussian densities w.r.t. $\{\bold{o}_n \}$. Therefore,
\begin{align}
    q^*(\bold{o}) = \prod_n \mathcal{N}(m_{o_n}, s_{o_n}) \label{eq:update:o}
\end{align}

where the mean $m_{o_n}$ and variance $s_{o_n}$ is given by,

\begin{align}
    s_{o_n} = \frac{1}{
    \sum_{k,t} \E{\U{ktn}}  + \E{\lambda_o} }, \qquad
     m_{o_n} = -s_{o_n} \sum_{k,t} \E{\U{ktn} \overline{\W{ktn}}}
\end{align}

\subsubsection{Updates for rank ARD/precision variables}

\begin{align}
    q^*(\bs{\lambda}) & \propto \exp\{\E[q(-\bs{\lambda})]{\log P(\X{}, \bold{Z}, \xi, \bs{\theta}, \omega)} \} \nonumber \\
    &\propto \exp\{\E{\log \prod_k P(\bold{U}_{k:} |\bs{\lambda}) \prod_n P(\bold{W}_{n:} |\bs{\lambda}) } + \log P(\bs{\lambda})\} \nonumber
\end{align}

\begin{align}
    q^*(\bs{\lambda})
    &= \prod_r \Gamma \Big( \bs{\lambda}_{r} \,\Big|\,
    \alpha_0 + \frac{K + N}{2}, \nonumber \\
    &\qquad \beta_0 + \frac{1}{2} \Big( \sum_{k=1}^K
    \mathbb{E}[\bold{U}_{kr}^2] + \sum_{n=1}^N \mathbb{E}[\bold{W}_{nr}^2] \Big)
    \Big) \label{eq:update:lambda}
\end{align}

\begin{align}
    q^*(\lambda_o)
    =\Gamma \Big( \lambda_o \,\Big|\,
    \alpha_0 + \frac{N}{2},
    \beta_0 + \frac{1}{2} \sum_{n=1}^N
    \mathbb{E}[\bold{o}_{n}^2]
    \Big) \label{eq:update:lambdaO}
\end{align}

 We select $\alpha_0$ and $\beta_0$ on a validation set (Appendix~\ref{appendix:section:hyperparameters}).

\subsubsection{Updates for auxiliary variables}
Using the augmented likelihood w.r.t. $\{ \U{ktn} \}$ \eqref{appendix:eq:augmented_likelihood:auxililiary},
\begin{align}
    q^*(\U{}) & \propto \exp\{\E[q(-\U{})]{\log P(\X{}, \bold{Z}, \xi, \bs{\theta}, \omega)} \}  \nonumber \\
    &\propto \exp \{
    \E{ \log P(\X{}| \bold{Z}, \xi) P(\U{}) } \} \nonumber \\
    &\propto \prod_{k,t,n} \exp \left ( - \frac{\U{ktn}}{2} \E{\F{ktn}^2} \right )  \text{PG}(\U{ktn}| \X{ktn} + \xi, 0) \nonumber \\
    \intertext{ Using the exponential tilting property of the PG distribution \citep{polson2013bayesian}} \nonumber \\
    q^*(\U{})&= \prod_{k,t,n}   \text{PG}(\U{ktn}| \X{ktn} + \xi, \sqrt{\E{\F{ktn}^2}}) \label{eq:update:auxiliary}
\end{align}

\subsection{Inference Algorithm}
\label{appendix:subsec:inference_algorithm}
\algdef{SE}[ESTEP]{EStep}{EndEStep}[1]{\textbf{E-step:} #1}{}%
\algtext*{EndEStep}%
\algdef{SE}[MSTEP]{MStep}{EndMStep}[1]{\textbf{M-step:} #1}{}%
\algtext*{EndMStep}%
\begin{algorithm}[H]
\caption{\tted\ Variational EM Algorithm }
\label{alg:vem}
\begin{algorithmic}[1]
\Require Iterations $I_{\mathrm{warm}} \le I_{\max}$
\State \textbf{Initialize:} $q(\bold{Z})$, $\xi$, and $\bs{\theta}$; identity warps ($a_k = b_k = 1$, $c_k = 0$) and trial factors $\bold{U}_k = \bold{1}$
\For{$i = 1, \dots, I_{\max}$}
    \EStep{given $\xi$, $\bs{\theta}$, and $\{a_k, b_k, c_k\}$}
        \If{$i > I_{\mathrm{warm}}$} \Comment{$\bold{U}_k = \bold{1}$ during warm-up}
            \State Update trial factors $q(\bold{U})$ \eqref{eq:update:U}
        \EndIf
        \State Update aligned temporal factors $q(\bold{V})$ \eqref{eq:update:V}
        \State Update neuron factors $q(\bold{W})$ \eqref{eq:update:W} and shared precision $q(\bs{\lambda})$ \eqref{eq:update:lambda}
        \State Update offset factors $q(\bold{o})$ \eqref{eq:update:o} and precision $q(\lambda_o)$ \eqref{eq:update:lambdaO}
        \State Update auxiliary variables $q(\U{})$ \eqref{eq:update:auxiliary}
    \EndEStep
    \MStep{given $q(\bold{Z})$}
        \State Optimize the dispersion parameter $\xi$ \citep{soulat2021probabilistic}
        \State Optimize the GP hyperparameters $\bs{\theta}$ w.r.t.\ ELBO
        \If{$i > I_{\mathrm{warm}}$} \Comment{identity warps during warm-up}
            \State Draw the reference trial $k_{\mathrm{ref}}$ uniformly at random
            \State Optimize the warping parameters $\{a_k, b_k, c_k\}_{k \neq k_{\mathrm{ref}}}$ w.r.t.\ ELBO
        \EndIf
    \EndMStep
\EndFor

\end{algorithmic}
\end{algorithm}

\textbf{Identifiability and warm initialization} Timing variability can be explained either by the warps or by new latent components. For example, if responses peak earlier on some trials than on others, the model can either shift a single component on each trial or add a later-peaking component and let the trial factors weight the two. We therefore warm-initialize the model by first fitting the ``trial-averaged'' activity, with the trial factors fixed to one and the warps to the identity, and then fitting all parameters jointly (Algorithm~\ref{alg:vem}).

In our experiments, we initialize $\xi$ using the average number of spikes across all trials, times, and neurons. For all factors except the trial factors, which are initialized to one (Algorithm~\ref{alg:vem}), we randomly drew samples from a uniform distribution, $\mathcal{U}(0, 1)$. By default, we run $I_{\max} = 500$ vEM iterations, the first $I_{\mathrm{warm}} = 100$ of which are warm-up iterations.

In addition, we initialized the warping functions as identity functions by setting the shape parameters to $a_k = 1$ and $b_k = 1$, and the shift parameter to $c_k = 0$. We initialized the lengthscale parameters for our temporal function to be 0.25 (a quarter of the trial length).

\subsection{Computational Complexity}
\label{appendix:subsec:complexity}
Each vEM iteration consists of a full E-step sweep, a moment-matching update of $\xi$, and one Adam step on the GP and warping parameters. With the state-space GP, the per-iteration cost of \tted\ is $O(KTNR^2 + KTR^3)$, which is linear in both the number of trials $K$ and time bins $T$. In contrast, a naive batch GP requires factorizing a $KTR \times KTR$ covariance matrix in both the update of $q(\{\bold{V}_k\})$ and the gradient of the GP and warping parameters, giving $O(KTNR^2 + (KTR)^3)$ per iteration, which is cubic in $K$ and $T$. Lower-order terms, such as sorting the warped times, $O(KT\log KT)$, and the $R \times R$ inversions, $O((K+N)R^3)$, are dominated. Since $N \geq R$ in practice, the cost of \tted\ reduces to $O(KTNR^2)$ per iteration, the same as VBGCP \citep{soulat2021probabilistic}, and thus trial alignment comes at no additional asymptotic cost.

\subsection{Stable Differentiation of the Warping Function}
\label{appendix:subsec:stable_differentiation}
The partial derivatives of the Kumaraswamy CDF in \eqref{eq: warping_function} with respect to the shape parameters $\{a_k, b_k\}$ can be numerically unstable as $\tfrac{t}{T_k-1} \to 0$ and $\tfrac{t}{T_k-1} \to 1$. To mitigate this, we rescale the normalized input $\hat{t} = \tfrac{t}{T_k-1}$ with a small $\epsilon = 10^{-5}$ before evaluating the CDF, mapping it onto $[\epsilon, 1-\epsilon] \subset (0,1)$ rather than $[0,1]$,
\begin{align}
    f(\hat{t}) = \epsilon + (1 - 2\epsilon)\, \hat{t}.
\end{align}
This rescaling moves the endpoints of the CDF away from 0 and 1 only negligibly and does not affect the endpoint argument for the shift $c_k$.

To allow for unconstrained optimization, we apply log-reparameterization on the shape parameters. For the shift parameter $c_k$, in practice, we bounded the support to a predefined maximum shift $(-c_{\max}, c_{\max})$.

%% file: sections/graphical_model.tex
    \begin{figure}[t!] %
    \centering
    \resizebox{0.8\linewidth}{!}{%
        \begin{tikzpicture}[
            node distance=1.0cm,
            every node/.style={font=\footnotesize},
            latent/.style={circle,draw,minimum size=14pt},
            obs/.style={circle,draw,fill=gray!20,minimum size=14pt},
            const/.style={circle,draw,minimum size=14pt},
            function/.style={minimum size=14pt},
            plate/.style={rectangle,draw,rounded corners,inner sep=5pt},
            sum/.style={circle,draw,minimum size=12pt},
        ]

        \node[const] (lambda_o) {$\lambda_o$};
        \node[latent, right=1.2cm of lambda_o] (o) {$\bold{o}$};
        \draw[->] (lambda_o) -- (o);

        \node[const, below=0.25cm of lambda_o] (f) {$\bold{f}$};
        \node[const, below=0.25cm of f] (Lambda_U) {$\bs{\lambda}$};
        \node[minimum size=14pt, below=0.25cm of Lambda_U] (Lambda_W) {};

        \node[function, left=0.2cm of f] (omega) {$\omega$};
        \draw[->] (omega) -- (f);

        \node[latent, right=1.2cm of f] (V) {$\bold{V}$};
        \draw[->] (f) -- (V);

        \node[latent, right=1.2cm of Lambda_U] (U) {$\bold{U}$};
        \node[latent, right=1.2cm of Lambda_W] (W) {$\bold{W}$};

        \node[latent, right=1.0cm of o] (Oktn) {$\cO{ktn}$};
        \node[latent, right=1.0cm of U] (Wktn) {$\W{ktn}$};
        \draw[->] (Lambda_U) -- (U);
        \draw[->] (Lambda_U) -- (W);

        \draw[->] (U) -- (Wktn);
        \draw[->] (V) -- (Wktn);
        \draw[->] (W) -- (Wktn);

        \node[latent, right=1.4cm of Oktn ] (pktn) {$p_{ktn}$};
        \draw[->] (Oktn) -- (pktn);
        \draw[->] (o) -- (Oktn);

        \draw[->] (Wktn) -- (pktn);

        \node[latent, below=1cm of pktn] (Uktn) {$\U{ktn}$};
        \draw[-] (pktn) -- (Uktn);

        \node[obs, right=1.6cm of pktn] (X) {$\mathcal{X}_{ktn}$};
        \draw[->] (pktn) -- (X);
        \draw[-] (Uktn) -- (X);

        \node[const, above=0.5cm of X] (xi) {$\xi$};
        \draw[->] (xi) -- (X);

        \node[plate, fit=(Oktn)(pktn)(X)(Wktn)] (rightplate) {};
        \node at (rightplate.south east) [above left=1mm] {$K\times T \times N$};

        \end{tikzpicture}
    }
    \caption{%
    Graphical model (plate notation) for \tted, showing all model variables.
    }
        \label{fig:graphical_model}
    \end{figure}
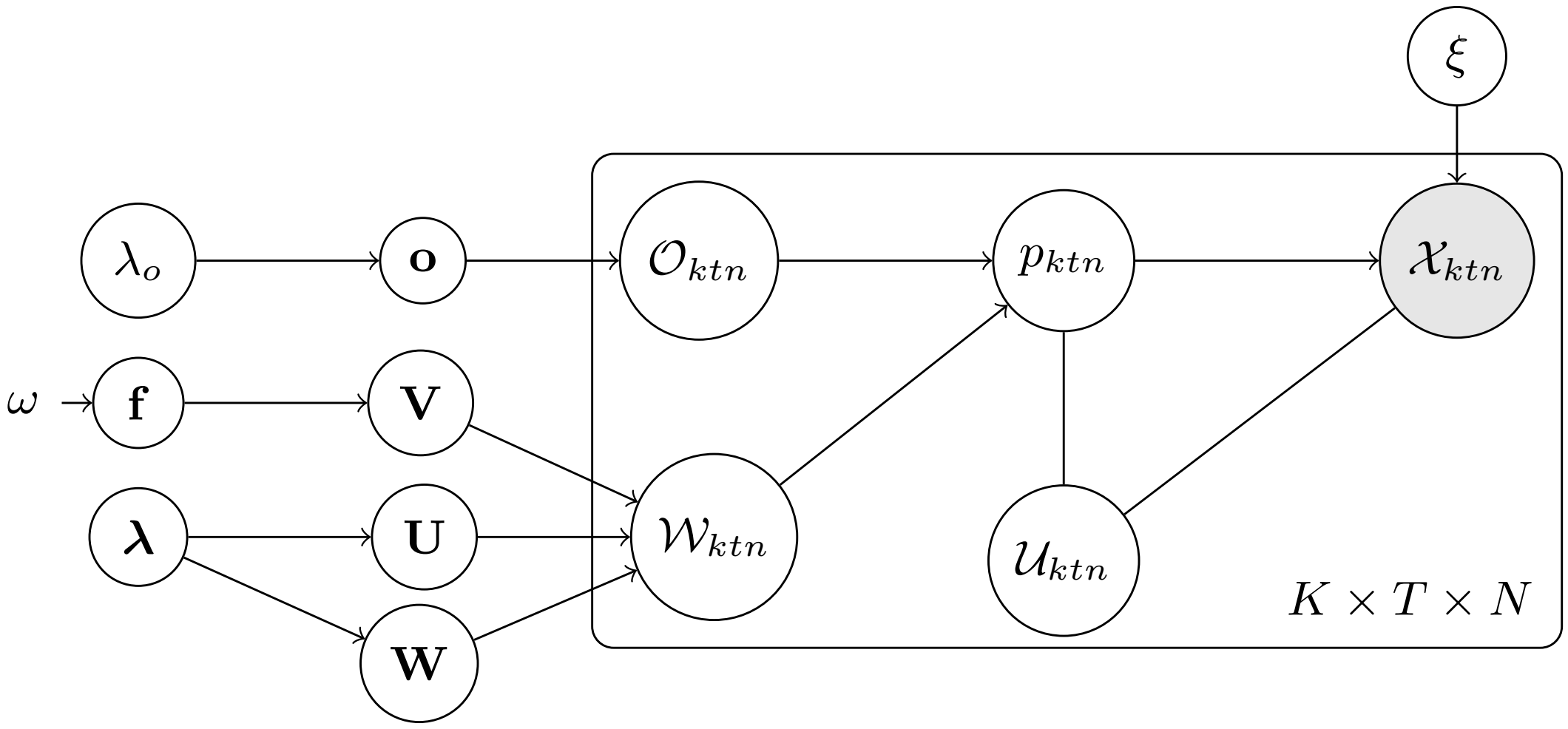